\documentclass[10pt, a4paper, logo]{qwenapplication}

\usepackage{amsmath,amsfonts,bm}
\usepackage{graphicx}
\usepackage{booktabs}
\usepackage{hyperref}
\usepackage{multirow}
\usepackage[numbers]{natbib}
\usepackage{caption}
\usepackage[capitalize,noabbrev]{cleveref}
\usepackage[normalem]{ulem}
\usepackage{tabularx}
\usepackage{siunitx}
\usepackage{array}
\usepackage{ragged2e}
\usepackage{algorithm}
\usepackage{algorithmic}
\usepackage[most]{tcolorbox}

\DeclareUnicodeCharacter{00D7}{\ensuremath{\times}}

\allowdisplaybreaks[1]

\title{Neural-to-Symbolic Web Content Extraction at Billion Scale}

\author[1,2]{Yang Zhou{*}}
\author[1]{Zhixian Xie}
\author[1]{Rijian Luo\textsuperscript{\dag}}
\author[1]{Lei Yan}
\author[1]{Pinhan Zhang}
\author[1]{Xiaozhao Wang}
\author[3]{Shengfeng He}

\affil[1]{Qwen Business Unit of Alibaba}
\affil[2]{Zhejiang University}
\affil[3]{Singapore Management University}


\begin{abstract}
Efficient web content extraction remains a fundamental challenge in web data mining. While large language models (LLMs) achieve remarkable extraction quality through their reasoning capabilities, applying them to billions of web pages via per-page inference is computationally prohibitive.
We propose \textbf{N}eural-to-\textbf{S}ymbolic \textbf{R}easoning (NSR), a paradigm that shifts LLMs from online inference engines to offline synthesizers of reusable symbolic programs. Instead of performing expensive per-page LLM inference, NSR distills LLM reasoning into compact \textit{Symbolic Decoders}, interpretable and deterministic programs that execute efficiently on CPUs at negligible cost. To enable scalable synthesis, NSR first partitions web pages into structurally consistent clusters, allowing pages with shared layouts to reuse the same decoder. It then introduces \emph{Agentic Searching}, where LLMs autonomously generate, evaluate, and refine candidate symbolic programs, ultimately synthesizing an expert symbolic decoder for each cluster.
NSR achieves state-of-the-art extraction quality across multiple benchmarks while producing higher-quality corpora for both LLM pre-training and Web-QA. We further deploy NSR in a production search engine processing over 50 billion web pages. By amortizing neural reasoning into reusable symbolic programs, NSR reduces GPU computation by orders of magnitude while preserving extraction quality, establishing a practical paradigm for interpretable, web-scale content extraction in the LLM era.
\end{abstract}

\begin{document}\sloppy

\maketitle

\section{Introduction}
The modern Web comprises hundreds of billions of pages~\citep{brin1998anatomy}, making it one of the largest and most rapidly evolving data sources available. Efficiently extracting structured information from this vast corpus remains a fundamental challenge in Web mining. Such extraction spans product attributes, event records, and relational facts, with applications in search engine indexing~\citep{brin1998anatomy,cambazoglu2011scalability}, knowledge base construction~\citep{dalvi2009webscale}, and large language model (LLM) pre-training~\citep{yang2025qwen3,achiam2023gpt,guo2025deepseek}.

\begin{figure}[t]
\centering
  \includegraphics[width=0.98\textwidth]{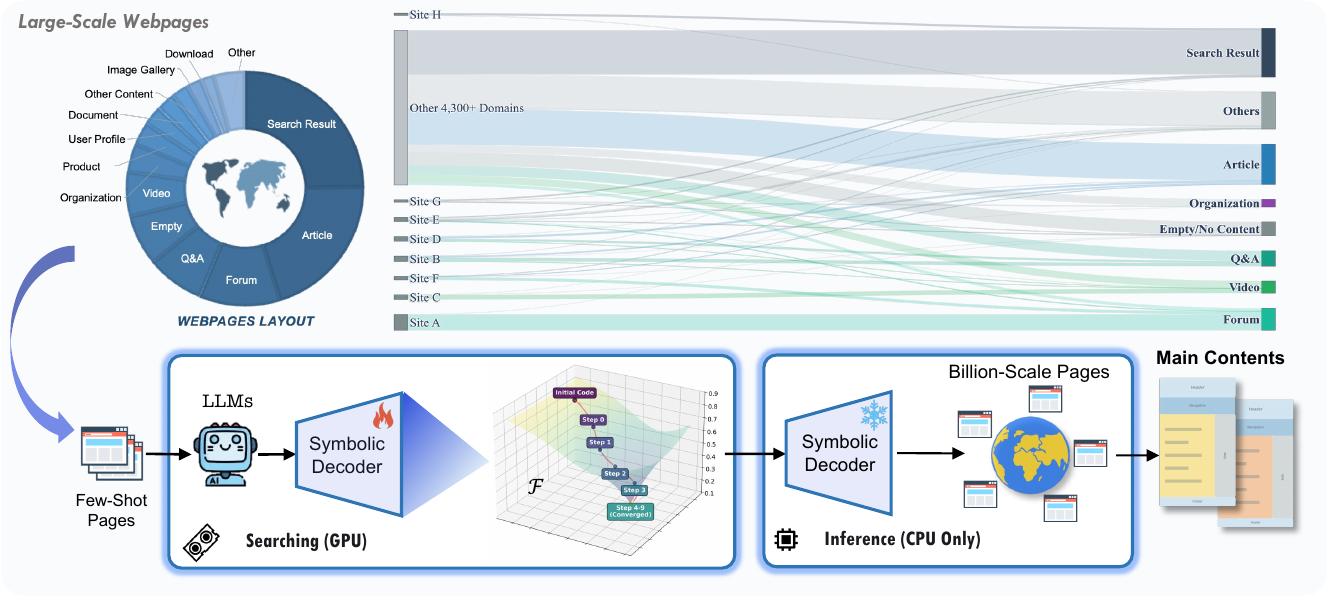}
  \vspace{-1.0em}
  \caption{We propose Neural-to-Symbolic Reasoning (NSR), a paradigm that amortizes costly LLM reasoning over a small set of representative pages into a deterministic, CPU-executable symbolic decoder, enabling billion-scale HTML extraction with zero online LLM inference cost. The optimization trajectory is visualized by embedding successive program revisions using TF-IDF~\citep{sparck1972statistical} and PCA \citep{abdi2010principal}, where the XY-plane captures semantic evolution, and the Z-axis denotes optimization loss.}
  \label{fig:intro}
\end{figure}

Early web content extraction methods rely heavily on hand-crafted rules and heuristic wrappers~\citep{magic_html,readability,barbaresi2021trafilatura}. Although effective for narrow and well-structured websites, they struggle with the structural diversity of the open Web~\citep{bamboat2022webcontent}. Extending such methods to web-scale corpora requires substantial manual engineering and continuous maintenance as websites evolve~\citep{cambazoglu2011scalability}. The emergence of LLMs has substantially changed this landscape~\citep{guan2024intelligent}. Models such as GPT-4~\citep{achiam2023gpt}, Qwen3~\citep{yang2025qwen3}, and DeepSeek-R1~\citep{guo2025deepseek} can follow natural-language instructions, reason over unstructured content, and extract structured information from diverse web pages without hand-engineered rules~\citep{bohra2025weblists,li2024uie_llm,ning2025survey,zhang2024automated}. By framing extraction as a language understanding task, LLM-based methods offer broad generalization across page formats with limited task-specific engineering, suggesting a path toward universal web extraction~\citep{tseriotis2025scraping}.

However, the per-page GPU inference paradigm underlying these methods is fundamentally incompatible with web-scale deployment. A production search engine may process tens of billions of pages~\citep{brin1998anatomy}; even under optimistic throughput assumptions, invoking an LLM for every page would require an enormous number of GPU forward passes and incur operational costs far beyond practical feasibility~\citep{li2024inference,stojkovic2024greener}. Prior work on LLM serving~\citep{li2024inference} and inference infrastructure~\citep{park2025inference} has extensively studied efficiency improvements, but such optimizations do not eliminate the underlying scaling bottleneck when the number of documents vastly exceeds the capacity of per-document neural inference.

This limitation raises a more fundamental question: \textit{Is it necessary to invoke an LLM on every page?} Our analysis of 20,000 web pages spanning more than 4,000 domains reveals a key observation: the template-level diversity of the Web is orders of magnitude lower than its domain diversity, as shown in Figure~\ref{fig:intro}. Despite the heterogeneity of their sources and content, most pages conform to a relatively small set of recurring layout structures, such as articles, forums, and search results. Thus, the Web is highly redundant at the structural level. Repeating the same neural reasoning across pages that share a layout is therefore not only expensive, but algorithmically wasteful.

This structural redundancy suggests a different paradigm. Rather than reasoning independently over every page, an LLM can reason over a small set of representative pages and encode the resulting extraction logic into a reusable executable form. Pages sharing the same structural pattern can then be processed without further model involvement. This approach amortizes the cost of neural reasoning across many pages, replacing an $O(N)$ GPU inference process with an encode-once, decode-many workflow.

Programs provide a natural abstraction for such reasoning reuse. Instead of solving the same problem repeatedly, humans often formalize the solution as an executable procedure that can be applied consistently and at negligible marginal cost. This motivates our central question: \textit{How can LLMs reliably synthesize programs that capture reusable web extraction logic?} The challenge is non-trivial because each program must generalize across a family of structurally similar pages rather than overfit to a single example.

We propose \textbf{NSR} (\textbf{N}eural-to-\textbf{S}ymbolic \textbf{R}easoning), a paradigm that redefines LLMs as offline knowledge encoders rather than online inference agents. NSR uses LLMs to compile extraction knowledge from representative pages into reusable \textit{symbolic decoders}. Specifically, it partitions the web corpus into \textit{structural clusters} and introduces \emph{Agentic Searching}, which iteratively generates, evaluates, and refines a cluster-specific decoder in a discrete program space. Each decoder is a compact, interpretable, and deterministic program that captures the extraction logic of its structural pattern and executes efficiently on CPUs without model involvement at deployment time.

Our contributions are threefold:
\begin{itemize}
\item We propose NSR, a neural-to-symbolic reasoning paradigm that transforms LLMs from online inference agents into offline knowledge encoders, distilling their reasoning into compact, interpretable symbolic decoders.
\item We introduce Agentic Searching, an iterative program synthesis framework that explores and optimizes cluster-specific decoders in a discrete symbolic space, enabling them to generalize across structurally similar pages.
\item We show that NSR achieves state-of-the-art extraction accuracy across multiple benchmarks and, for the first time, demonstrates the practical feasibility of LLM-guided extraction over a 50-billion-page corpus at substantially reduced computational cost.
\end{itemize}

\section{Related Work}

\subsection{Web Content Extraction}

Web content extraction is a longstanding problem in Web mining. Early wrapper induction methods~\cite{kushmerick1997wrapper} learned extraction rules from recurring templates, while record-level clustering approaches~\cite{zheng2009wrapper} exploited structural regularities across pages. DOM-based systems~\cite{gupta2003dom} further leveraged hierarchical page structure to separate main content from boilerplate. Although effective in constrained settings, these methods often require substantial manual engineering and are brittle to layout variation and website evolution.

Recent work has introduced neural models for HTML extraction to reduce reliance on hand-crafted heuristics. Dripper~\cite{liu2025dripper} formulates content extraction as constrained sequence labeling with language models to improve throughput. ReaderLM-v2~\cite{wang2025readerlm} uses a 1.5B-parameter model to convert raw, long-context HTML directly into Markdown. HiParse~\citep{fu2026hiparse} reduces extraction cost by routing pages to different rules or models. Nevertheless, results on the WCXB benchmark~\cite{foley2026wcxb} suggest that neural extractors still face challenges in generalization and large-scale deployment cost.

A related line of work formulates extraction as semantic reasoning. Unified information extraction frameworks~\cite{li2024uie_llm} use LLMs and multi-task learning to handle heterogeneous structures, while pre-trained representations~\cite{song2023keyphrase} improve general keyphrase extraction. For dynamic and interactive settings, WebLists~\cite{bohra2025weblists} employs an executable LLM agent that generates page-specific scraping scripts. These approaches improve flexibility, but they typically require model inference or script generation for individual pages. In contrast, NSR amortizes LLM reasoning across structurally similar pages by synthesizing a reusable symbolic decoder for each cluster.

\subsection{LLM-Powered Web Agents}

A growing body of work studies LLM-powered agents that navigate and interact with websites by interpreting page content, reasoning over user instructions, and executing sequences of browser actions.

A growing body of work studies LLM-based web agents that interpret page content, reason over user instructions, and execute browser actions in interactive environments. Existing work spans both environment design and agent architecture. On the environment side, WebArena~\cite{zhou2024webarena}, VisualWebArena~\cite{koh2024visualwebarena}, Mind2Web~\cite{deng2023mind2web}, WebCanvas~\cite{pan2024webcanvas}, and BrowserGym~\cite{duan2024browsergym} provide increasingly realistic settings for evaluating web navigation, grounding, and interaction. On the agent side, SeeAct~\cite{zheng2024seeact} and WebVoyager~\cite{he2024webvoyager} emphasize visual grounding, Chae et al.~\cite{chae2025worldmodel} incorporate world models for planning, AdaptAgent~\cite{verma2025adaptagent} studies adaptation to unseen websites, Shlomov et al.~\cite{shlomov2024grounding} analyze grounding and planning failures, and PagePilot~\cite{yeh2026pagepilot} explores a multi-agent decomposition of planning, perception, and action. Xue et al.~\cite{xue2025illusion} further question whether gains on current benchmarks reliably translate to real-world web capability.

These studies primarily target interactive task completion, where agents must reason and act online for each request. NSR addresses a different setting: large-scale, repeated extraction from structurally related pages. Rather than invoking an agent for every page, NSR uses LLMs offline to synthesize deterministic decoders that can be executed repeatedly without further model inference.

\section{Methodology}
\subsection{Problem Formulation}
Let $\mathbf{C}=\{C_1, C_2, \ldots, C_m\}$ denote a collection of web page clusters, where each cluster $C_j$ contains HTML pages drawn from an underlying structural distribution $\mathcal{D}_j$. For a given cluster $C_j$, we formulate web content extraction as a program search problem over the space $\mathcal{F}$ of syntactically valid programs. The objective is to minimize the expected extraction risk:
\begin{equation}
    f^*_j = \arg\min_{f \in \mathcal{F}} \mathbb{E}_{h \sim \mathcal{D}_j} \bigl[\mathcal{L}\bigl(f(h),\; y(h)\bigr)\bigr],
    \label{eq:extraction_objective}
\end{equation}
\noindent where $y(h)$ is the ground-truth content of page $h$, $f$ is an executable extraction program, and $\mathcal{L}$ measures the discrepancy between the extracted and ground-truth content. In practice, this is approximated by the empirical risk over the cluster samples, i.e., 
$\frac{1}{|C_j|}\sum_{h \in C_j} \mathcal{L}(f(h), y(h))$. 
The global objective is to find the optimal program for each cluster independently, yielding a set of dedicated symbolic decoders $\{f^*_j\}_{j=1}^{m}$.

However, directly searching $\mathcal{F}$ is intractable due to its discrete and combinatorially vast nature. We therefore leverage a frozen LLM $\mathcal{M}_\phi$ as a neural search agent. Rather than enumerating candidate programs explicitly, $\mathcal{M}_\phi$ proposes and refines programs through iterative sampling. Let $\mathcal{F}_\phi \subseteq \mathcal{F}$ denote the support of the LLM's generative distribution, defined as $\mathcal{F}_\phi = \{f \mid P_\phi(f \mid p, \mathcal{H}_j) > 0\}$, where $p$ is the prompt and $\mathcal{H}_j$ is the external context (e.g., HTML samples, execution feedback). The optimization is thus recast as searching within the LLM's feasible program space:
\begin{equation}
    f^*_j \approx \arg\min_{f \in \mathcal{F}_\phi} \mathbb{E}_{h \sim \mathcal{D}_j} \bigl[\mathcal{L}\bigl(f(h),\; y(h)\bigr)\bigr].
    \label{eq:llm_sampling}
\end{equation}
\noindent Since $\mathcal{M}_\phi$ is frozen, the optimization reduces to finding the optimal sequential decision trajectory (i.e., the iterative refinement of context $\mathcal{H}_j$) that converges to $f^*_j$. At convergence, the neural search concludes, and the resulting symbolic program takes over as a fully autonomous, model-free decoder at deployment time.

\begin{figure}[t]
    \centering
    \includegraphics[width=\textwidth]{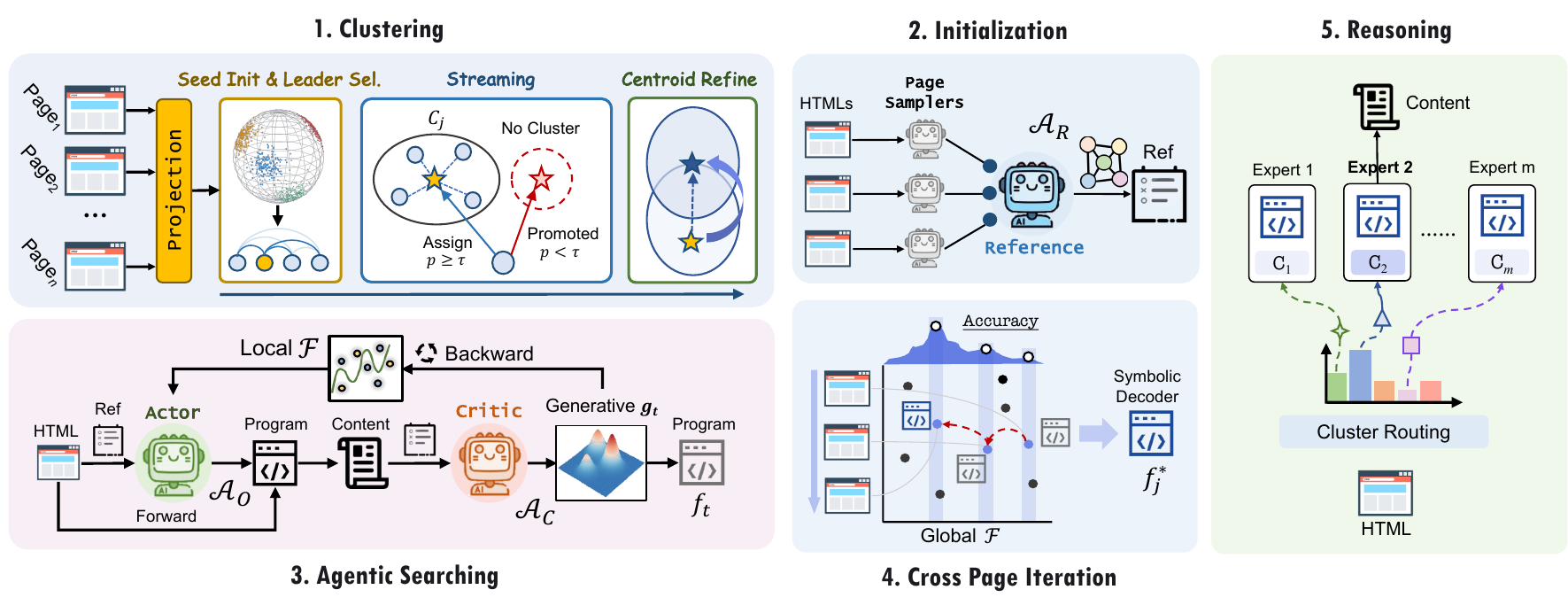}
    \vspace{-1.5em}
    \caption{Overview of NSR. The framework reformulates HTML content extraction as a cluster-level symbolic optimization process across five key phases: 
(1) \textbf{Clustering}: Raw web pages are grouped into structurally homogeneous clusters. 
(2) \textbf{Initialization}: The Reference Agent ($\mathcal{A}_R$) leverages Page Samplers ($\mathcal{S}_p$) to analyze cross-page structures and establish the extraction reference. 
(3) \textbf{Agentic Searching}: The Critic Agent ($\mathcal{A}_C$) and Actor Agent ($\mathcal{A}_O$) engage in an adversarial loop on a single page to generate and refine the program $f_t$. 
(4) \textbf{Cross-page Iteration}: The program is iteratively optimized across diverse pages within the cluster to search optimal program. 
(5) \textbf{Reasoning}: The symbolic decoder is deployed for pure-CPU inference on unseen pages.}
    \label{fig:overview}
\end{figure}

\subsection{Web Page Structural Clustering}
\paragraph{\textbf{Structural Signature and Projection.}}
While an ideal extraction system might employ a single universal program, such a monolithic decoder would need to encode an intractable number of structural rules, inevitably failing to capture generalizable patterns across the highly diverse open Web. We therefore adopt a \textbf{Mixture-of-Experts (MoE) paradigm}: we partition the web corpus into structurally homogeneous clusters $\{C_j\}$ and synthesize a dedicated expert program $f^*_j$ for each cluster, routing incoming pages to the appropriate expert at inference time.

Specifically, each page $h$ is encoded into a fixed-length structural signature $\psi(h)$ via breadth-first DOM traversal. It captures topological fingerprints, including per-node tags, identifiers, accumulated text length, and descendant link counts. Structural similarity between $h_i$ and $h_j$ is then assessed by a parameterized similarity metric $\mathcal{G}$:
\begin{equation}
    p_{ij} = \mathcal{G}\bigl(\sigma(\psi(h_i),\, \psi(h_j))\bigr),
    \label{eq:similarity}
\end{equation}
\noindent where $\sigma(\cdot, \cdot)$ computes a 22-dimensional similarity vector from the two digests, capturing global structural similarity, CSS selector overlap, child-sequence differences, URL path overlap, and navigation element similarity. A pair is deemed structurally similar when $p_{ij} \geq \tau$, where $\tau$ is selected by maximizing pair-level F1 on a held-out validation set of host-disjoint pages.

\paragraph{\textbf{Prototype-Based Scalable Clustering.}}
Given the similarity metric $\mathcal{G}$, computing the full $O(n^2)$ affinity matrix (as required by DBSCAN~\citep{ester1996density}) is computationally prohibitive for billion-scale corpora. Instead, we propose a scalable, \textit{prototype-based clustering algorithm} that operates in $O(n \cdot |L|)$ time, where $|L|$ is the number of cluster leaders. The algorithm proceeds via four algorithmic stages:
    \textbf{Seed Initialization:} A seed batch of URLs is agglomerated via union-find to initialize cluster leaders. Each leader is elected as the node maximizing the average intra-cluster similarity.
    \textbf{Prototype Assignment:} Remaining URLs are greedily assigned to the most similar eligible leader satisfying $p_{ij} \geq \tau$. If no eligible leader exists, the URL is promoted as a new cluster prototype. 
    \textbf{Centroid Refinement:} To adapt to drifting structural patterns as stream size scales, we trigger a leader re-election within cluster $C$ whenever its size doubles ($|C| \rightarrow 2|C|$), updating the centroid to the node maximizing internal similarity.
    \textbf{Inter-Leader Reconciliation:} To repair missed merges caused by the sequential assignment ordering, an inter-leader reconciliation step merges any cluster pair $(C_i, C_j)$ whose leaders satisfy:
    \begin{equation}
        p_{l_i l_j} = \mathcal{G}\bigl(\sigma(\psi(l_i),\, \psi(l_j))\bigr) \geq \tau,
        \label{eq:reconciliation}
    \end{equation}
    where $l_i$ and $l_j$ denote the newly elected leaders of $C_i$ and $C_j$, respectively.
Importantly, owing to its linear complexity and low memory footprint, our clustering method can run efficiently on standard \textbf{CPU architectures} without expensive GPU acceleration.

\subsection{Multi-Agent for Symbolic Searching}
The iterative refinement of symbolic programs is orchestrated by a triad of specialized LLM agents, as illustrated in Figure~\ref{fig:overview}. We conceptualize this multi-agent collaboration as a closed-loop optimization process over the discrete program space.

\textbf{Reference Agent ($\mathcal{A}_R$).} 
The Reference Agent $\mathcal{A}_R$ analyzes the structural characteristics of the cluster $C_j$ to identify invariant DOM patterns. It formulates a high-level extraction strategy that delineates the main content from boilerplate. Formally, $\mathcal{A}_R$ induces a structural prior that serves as the optimization objective and strictly constrains the feasible search space for the Actor Agent.

\textbf{Actor Agent ($\mathcal{A}_O$).} 
Acting as the symbolic optimizer, the Actor Agent $\mathcal{A}_O$ parameterizes the policy update. Given the structural prior from $\mathcal{A}_R$ and the current program state $f_t$, $\mathcal{A}_O$ synthesizes or refines the executable code. During the iterative refinement, it consumes the natural-language feedback $g_t$ from the Critic to perform targeted structural modifications, yielding the next program state $f_{t+1}$.

\textbf{Critic Agent ($\mathcal{A}_C$).} 
The Critic Agent $\mathcal{A}_C$ functions as a semantic discriminator and reward model. It executes the current program $f_t$ on sample pages within $C_j$ and evaluates the extracted output against the reference strategy of $\mathcal{A}_R$. By identifying discrepancies between the predicted and expected content structures, $\mathcal{A}_C$ generates a structured natural-language gradient $g_t$ to guide the subsequent policy update of $\mathcal{A}_O$.

Together, these agents form an adversarial optimization loop: $\mathcal{A}_R$ defines the target landscape, $\mathcal{A}_O$ proposes candidate programs, and $\mathcal{A}_C$ evaluates the candidates and provides corrective feedback to navigate the discrete search space.

\subsection{Agentic Searching of Symbolic Decoders}

\paragraph{\textbf{Initialization via Hierarchical Probing.}}
The Reference Agent $\mathcal{A}_R$ must first establish a reliable understanding of the content structure of $C_j$ to constrain the search space. However, identifying the main content from a single page is ill-posed, as the target content is inherently the unique signal that can only be isolated through cross-page comparison~\cite{pomikalek2011removing, kohlschutter2010boilerplate}. Furthermore, aggregating raw, verbose HTML from multiple pages rapidly exhausts the LLM context window. To mitigate this, $\mathcal{A}_R$ operates as a hierarchical agent system: it dispatches a set of lightweight \textit{Page Samplers} $\mathcal{S}_p$ to independently probe individual pages and propose candidate content regions. $\mathcal{A}_R$ then aggregates these localized observations to synthesize a global extraction strategy, effectively bypassing the context-length bottleneck.

\paragraph{\textbf{Code Searching via Generative Approximate Gradient.}}
Given the extraction strategy, the Actor $\mathcal{A}_O$ searches the program space $\mathcal{F}$ on a sampled page $h_i \in C_j$. In the \textit{forward pass}, the current program $f_t$ is executed to yield the extracted content $y_t = f_t(h_i)$. The loss is then computed by $\mathcal{A}_C$ via a semantic discriminator $d$ that measures the discrepancy between $y_t$ and the reference as
$\mathcal{L}_t = d\bigl(y_t,\; \mathcal{A}_R(C_j)\bigr)$.
In the \textit{backward pass}, since the program space $\mathcal{F}$ is discrete and non-differentiable, classical backpropagation ($\nabla_f \mathcal{L}_t$) is undefined. We therefore introduce a \textit{generative approximate gradient} $g_t$ as a formal proxy. The Critic Agent $\mathcal{A}_C$ approximates this theoretical gradient by generating a natural-language reward signal:
\begin{equation}
    g_t \approx \nabla_f \mathcal{L}_t \triangleq \mathcal{A}_C\bigl(y_t,\; \mathcal{A}_R(C_j)\bigr).
    \label{eq:gen_gradient}
\end{equation}

Unlike continuous numerical gradients, $g_t$ encapsulates both the nature and direction of the required structural adjustment in natural language. The Actor Agent $\mathcal{A}_O$ then executes the update step in the program space:
\begin{equation}
    f_{t+1} = \mathcal{A}_O\bigl(f_t,\; -\eta \cdot g_t\bigr),
    \label{eq:update_step}
\end{equation}
\noindent where $\eta$ denotes the step size (learning rate) of the code revision. This forward-backward loop iterates until the program converges to a local optimum $f^{(i)}$ that correctly extracts content from $h_i$.

\paragraph{\textbf{Cross-Page Iteration as Stochastic Optimization.}}
A program optimized solely on a single page $h_i$ is prone to overfitting its idiosyncrasies, failing to generalize across the structural variations within $C_j$. The true global optimum $f^*_j$ must minimize the expected empirical risk across the entire cluster distribution:
\begin{equation}
    f^*_j = \arg\min_{f \sim P_{\mathcal{A}_O}} \mathbb{E}_{h \sim \mathcal{D}_j} \bigl[\mathcal{L}\bigl(f(h),\; \mathcal{A}_R(C_j)\bigr)\bigr].
    \label{eq:global_opt}
\end{equation}

The cross-page iteration phase extends the search from local to global by framing it as a stochastic optimization process. At each iteration $t$, a new page $h_i$ is sampled from $C_j$. The program $f_t$ inherited from the previous step serves as the initialization, analogous to carrying over the parameter state in Stochastic Gradient Descent (SGD). By progressively exposing the program to diverse page instances, each gradient-guided update accumulates cross-page structural knowledge, driving the optimization toward $f^*_j$. This process continues for a maximum of $h_{\max}$ pages to ensure robust generalization.

\paragraph{\textbf{Neural-to-Symbolic Reasoning.}}
At convergence, the trajectory of generative gradients $\{g_t\}$ serves as a distillation channel, projecting the LLM's latent structural and semantic heuristics into the symbolic space. The optimal program $f^*_j$ thus distills and crystallizes into a deterministic symbolic decoder. This decoder encapsulates the model's extraction reasoning over $C_j$ in a compact, interpretable, and executable form. By fully decoupling the synthesized decoder from the LLM, \textsc{NSR} enables zero-cost, CPU-only deployment without any further neural inference.

\section{Experiments}
\paragraph{\textbf{Implementation Details.}}
Our agentic searching is implemented in native Python. We instantiate Qwen3.6-27B~\cite{yang2025qwen3} for all agents and execute training tasks on 32 NVIDIA H20 141GB GPUs. The maximum number of cross-page iterations $T_{\max}$ is set to $10$. The clustering similarity threshold $\tau$ is set to $0.7$. The pairwise similarity classifier (LightGBM) operates on the feature vector comprising four groups: (1) 5 basic structural similarity metrics including global structure score $S$, CSS selector overlap (Jaccard and cosine), child-node list overlap, tag-path overlap, and pure-text similarity. (2) 10 subsequence difference features derived from layer-wise tag-id-class sequences of the two DOM trees. (3) 3 URL path features capturing Jaccard and token-level overlap. (4) 4 navigation features computed as Jaccard and cosine similarities over breadcrumb and \textit{<nav>} tag token sets.

\begin{table}[t]
\centering
\caption{Quantitative comparison of NSR against SOTAs. ``*'': reported in the original paper, ``-'': not reported. Programs failing execution are assigned an F1/Normalized ED score of 0.}
\label{tab:benchmarks}
\resizebox{0.85\textwidth}{!}{%
\begin{tabular}{llcccccc}
\toprule[1.5pt]
\multirow{2}{*}{\textbf{Type}} & \multirow{2}{*}{\textbf{Methods}} & \multicolumn{2}{c}{\textbf{WebMainBench}} & \multicolumn{2}{c}{\textbf{WCXB}} & \multicolumn{2}{c}{\textbf{RichMainBody}} \\ 
\cmidrule(lr){3-4} \cmidrule(lr){5-6} \cmidrule(lr){7-8}
& & F1 Score & Normalized ED & F1 Score & Normalized ED & F1 Score & Normalized ED \\ 
\midrule

\multirow{10}{*}{\textit{Symbolic-Based}}
& magic-html \citep{magic_html}                 & 0.7107 & 0.6832 & 0.6019 & 0.6496 & 0.3984 & 0.4578 \\
& Readability \citep{readability}               & 0.6127 & 0.5914 & 0.5282 & 0.5644 & 0.3542 & 0.3887 \\
& Trafilatura \citep{barbaresi2021trafilatura}  & 0.6231 & 0.6564 & 0.6778 & 0.7142 & 0.3894 & 0.4817 \\
& Resiliparse \citep{bevendorff2018elastic}          & 0.6620 & 0.6692 & 0.6436 & 0.6711 & 0.4123 & 0.4481 \\
& html2text \citep{html2text_pypi}              & 0.4701 & 0.3939 & 0.5089 & 0.5059 & 0.3096 & 0.3518 \\
& BoilerPy3 \citep{boilerpy3}                   & 0.5476 & 0.5582 & 0.6350 & 0.6437 & 0.2268 & 0.2194 \\
& GNE \citep{gne}                               & 0.4661 & 0.4947 & 0.3277 & 0.3419 & 0.3395 & 0.3826 \\
& news-please \citep{hamborg2017news}           & 0.4801 & 0.4740 & 0.6274 & 0.6484 & 0.2584 & 0.2839 \\
& jusText \citep{pomikalek2012building}         & 0.4820 & 0.4825 & 0.6098 & 0.5927 & 0.0024 & 0.0491 \\
& Goose3 \citep{goose3}                         & 0.4379 & 0.4248 & 0.5699 & 0.5455 & 0.0031 & 0.0497 \\

\midrule
\multirow{3}{*}{\textit{Neural-Based}}
& ReaderLM-v2 \citep{wang2025readerlm}          & 0.8845 & 0.8612 & 0.8142 & 0.7930 & 0.6214 & 0.7328 \\
& Dripper-DS \citep{liu2025dripper}             & 0.9098\rlap{*} & - & - & - & - & - \\
& Dripper-Base \citep{liu2025dripper}           & 0.8925\rlap{*} & - & 0.8201 & 0.8002 & 0.6693 & 0.7513 \\

\midrule
\multirow{2}{*}{\textit{Hybrid-Based}}
& \cellcolor{blue!10}\textsc{NSR-Page}                   & \cellcolor{blue!10}\textbf{0.9150} & \cellcolor{blue!10}\textbf{0.9011} & \cellcolor{blue!10}\textbf{0.8412} & \cellcolor{blue!10}\textbf{0.8247} & \cellcolor{blue!10}\textbf{0.7384} & \cellcolor{blue!10}\textbf{0.7981} \\
& \cellcolor{blue!10}\textbf{\textsc{NSR-Cluster}}       & \cellcolor{blue!10}0.9137 & \cellcolor{blue!10}0.8984 & \cellcolor{blue!10}0.8390 & \cellcolor{blue!10}0.8211 & \cellcolor{blue!10}0.7342 & \cellcolor{blue!10}0.7937 \\
\bottomrule[1.5pt]
\end{tabular}%
}
\end{table}

\paragraph{\textbf{Evaluation.}}
For fair comparison, all extracted contents are uniformly formatted in Markdown. We report \textbf{ROUGE-N F1} score (N=5, tokenized by jieba) as the primary metric, following Liu et al. \cite{liu2025dripper}. We additionally report normalized \textbf{Edit Distance} (ED) to capture text ordering and exact sequence matching that n-gram overlap metrics cannot reflect.

\paragraph{\textbf{Datasets.}} 
We evaluate NSR on three benchmarks of increasing scale and diversity. (1) \textbf{WebMainBench}~\cite{liu2025dripper} is a rigorously annotated dataset of 7,809 samples that enables standardized evaluation.
(2) \textbf{WCXB} \citep{foley2026wcxb} is a multi-type benchmark of 2,008 human-annotated web pages spanning 7 page types and 1,613 domains, to evaluate robustness on structurally diverse pages such as forums, products, and collections.
(3) To evaluate generalization across diverse layouts, we contribute \textbf{RichMainBody}, a cluster-level dataset containing 8,732 URLs from 96 hosts across 24 layouts, partitioned into 100 structural clusters. We randomly sample hosts from the web and group structurally similar pages to draw target URLs. This cluster-level strategy ensures broad structural coverage and avoids high-frequency layout bias~\cite{broder2000graph}. We randomly partition each structural cluster by sampling 10 pages as the training sample for offline agentic searching, while reserving remaining pages as the unseen test set. It provides a realistic benchmark to evaluate both page-level and cluster-based extraction paradigms under identical distributions.

\subsection{Results Analysis}
\paragraph{\textbf{Comparison with SOTAs.}} Since NSR requires \textbf{cluster-scale} corpora, previous page-level benchmarks (e.g., WebMainBench, WCXB) cannot be directly applied due to their lack of natural clusters. For fair comparisons, we adapt our evaluation using two pragmatic settings.
(1) \textbf{\textsc{NSR-Page}}: We treat each individual page as an isolated cluster to search a page-specific decoder. Although heavy, this directly validates the feasibility of our agentic searching on single instances.
(2) \textbf{\textsc{NSR-Cluster}}: For each page in the dataset, we retrieve its same-cluster pages from an open web corpus to reconstruct its structural cluster. We then apply our agentic searching on this reconstructed cluster to obtain the symbolic decoder, which is subsequently applied to the target page. This setting reflects how NSR generalizes and deploys in practical applications, where all pages in the dataset are processed solely via CPU inference.

We present the comparative result in Table~\ref{tab:benchmarks}. 
While traditional heuristic-based extractors yield reasonable baselines by leveraging text density classification (e.g., \textit{boilerpy3} \cite{boilerpy3}, \textit{jusText} \cite{pomikalek2012building}, \textit{GNE} \cite{gne}) or DOM-node scoring rules (e.g., \textit{goose3} \cite{goose3}, \textit{readability-lxml} \cite{readability}, \textit{magic-html} \cite{magic_html}), \textsc{NSR} consistently and significantly outperforms them across all benchmarks. More crucially, our program-driven approach surpasses state-of-the-art neural-based models, including \textit{ReaderLM} \cite{wang2025readerlm}, and \textit{Dripper} \cite{liu2025dripper}. Although our decoders execute as lightweight symbolic programs, they consistently outperform these heavy deep-learning counterparts. Remarkably, \textsc{NSR-27B} (synthesized using a 27B parameter search agent) outperforms \textit{Dripper-DeepSeek-V3.2} \cite{liu2025dripper}, which is powered by an ultra-large model exceeding 300 billion parameters.

The cluster-based deployment setting remains highly competitive. \textsc{NSR-Cluster} achieves 0.9137/0.8984 on WebMainBench, 0.8390/0.8211 on WCXB, and 0.7342/0.7937 on RichMainBody in F1/Normalized ED, remaining very close to \textsc{NSR-Page} despite using reconstructed clusters and reusable decoders. This small gap suggests that the benefits of \textsc{NSR} transfer well from page-specific search to practical cluster-level deployment.

\begin{figure}[t]
    \centering
    \includegraphics[width=0.78\textwidth]{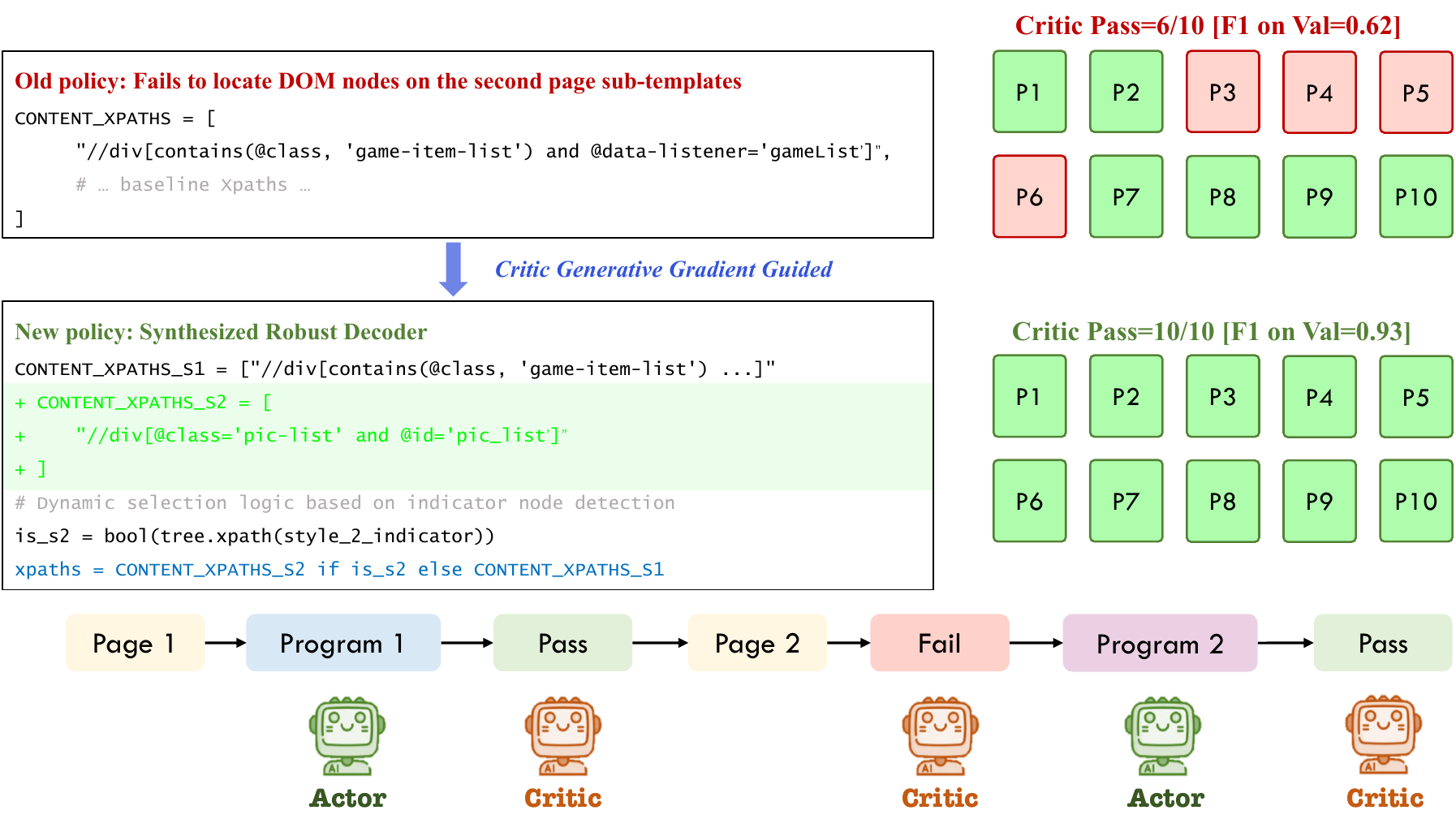}
    \caption{The Actor-Critic code iteration and repair process (Old policy vs New policy).}
    \label{fig:repair_detail}
\end{figure}

\paragraph{\textbf{How Do the Actor and Critic Work?}}
To unlock the black box of agentic searching, we analyze how \textsc{NSR} iteratively repairs fragile decoders and propagates generalization across structural clusters. As illustrated in Figure~\ref{fig:repair_detail}, the initial draft often hardcodes static absolute paths, leading to catastrophic extraction failures on heterogeneous sub-templates (e.g., ``Style 2'' pages). Instead of randomly perturbing the symbolic space, our framework leverages the natural language diagnostics $g_t$ of the Critic $\mathcal{A}_C$ to guide the Actor $\mathcal{A}_O$. The Actor successfully synthesizes a multi-template routing mechanism in $v_1$ using dynamic indicators, driving code evolution to converge monotonically toward crystallization. Deploying this crystallized decoder on the cluster immediately boosts the extraction performance from $F_1 = 62.2\%$ to $93.4\%$, achieving a $10/10$ page-pass rate. This zero-shot scaling proves that patching a symbolic bug on a sampled page dynamically immunizes all unseen cluster members sharing the same generative schema.

\subsection{Ablation Studies}
\paragraph{\textbf{Selection of Clustering Threshold.}}
The clustering threshold $\tau$ directly balances search difficulty against computational cost. A coarser threshold groups diverse pages into fewer clusters, which drastically increases the difficulty of symbolic code search. Conversely, a finer threshold simplifies program synthesis but yields too many clusters, leading to prohibitive offline LLM search costs. We empirically calibrate $\tau$ to optimize this trade-off.

As analyzed in Table~\ref{tab:threshold_tau}, we evaluate this trade-off by scaling metrics across different granularities. At a coarse threshold ($\tau=0.3$), although the cluster count is minimal, the search difficulty spikes, requiring an average of $9.20$ steps and yielding a poor $F_1$-score of $42.1\%$ due to the extreme structural diversity within each cluster. At the other end, a fine threshold ($\tau=0.9$) simplifies the search to $1.40$ steps but causes a cluster explosion, inflating the offline cost to an impractical $315$ million tokens with negligible accuracy gains . Therefore, $\tau=0.7$ serves as the optimal point. NSR requires an average of 4.68 agentic search steps to successfully compile, securing a robust extraction $F_1$-score of 0.7342 while maintaining a highly cost-efficient offline footprint.

\begin{table}[h]
\centering
\caption{Sensitivity analysis of the clustering threshold $\tau$ on RichMainBody.}
\label{tab:threshold_tau}
\resizebox{0.78\textwidth}{!}{%
\begin{tabular}{c|cccc}
\toprule
\textbf{Threshold $\tau$} & \textbf{No. of} & \textbf{Avg. Search} & \textbf{Extraction} & \textbf{Offline LLM Cost} \\
(Granularity) & \textbf{Clusters} & \textbf{Steps} & \textbf{$F_1$-Score} & \textbf{(Million Tokens)} \\
\midrule
0.3 (Coarse)    & 12 & 9.20 & 0.4213 & 22.4 \\
0.5    & 48 & 7.14 & 0.6157 & 69.8 \\
\rowcolor[HTML]{EFEFEF}
\textbf{0.7 (Optimal)} & \textbf{100} & \textbf{4.68} & \textbf{0.7342} & \textbf{92.4} \\
0.8      & 174 & 2.65 & 0.7366 & 116.5 \\
0.9 (Fine) & 312 & 1.42 & 0.7484 & 314.8 \\
\bottomrule
\end{tabular}
}
\end{table}

\paragraph{\textbf{Justifying Multi-Agent Roles.}}
We evaluate five architectural configurations on RichMainBody to verify the contribution of each component (Table~\ref{tab:comprehensive_ablation}):
(1) \textit{Single-Step Gen}: bypasses agentic search to generate extraction code in a single LLM forward pass;
(2) \textit{w/o $\mathcal{A}_R$}: removes structural priors, forcing local heuristic-based evaluation;
(3) \textit{w/o $\mathcal{A}_C$}: disables generative approximate gradients $g_t$, leaving the Actor without diagnostic feedback;
(4) \textit{w/o $S_p$ (Single-Page)}: deactivates hierarchical samplers, forcing $\mathcal{A}_R$ to plan targets from an isolated page; 
(5) \textit{Random Clustering}: replaces our structural clustering with random page assignment and;
(6) \textit{Full Framework (Default)}.
As shown in Table~\ref{tab:comprehensive_ablation}, \textit{Single-Step Gen} performs poorly ($\text{F1}=0.513$), proving single-step reasoning cannot resolve heterogeneous web layouts. Removing $\mathcal{A}_R$ plunges performance by $12.1\%$ as the search easily drifts into extracting noisy boilerplate without global constraints. Deactivating Page Samplers ($S_p$) drops F1 to $0.597$ and inflates search steps to $7.15$, validating that single-page content identification is ill-posed and requires cross-page structural alignment. Notably, disabling the Critic ($\mathcal{A}_C$) yields the lowest code compilation rate $71.0\%$ due to the absence of debugging feedback and early-stopping signals. \textit{Random Clustering} leads to a catastrophic performance decay without converging. The search is forced to operate over an unconstrained symbolic space where the extraction requirements of divergent layouts mutually conflict, preventing the Actor from searching the optimal program.
The full \textsc{NSR} achieves the optimal balance, securing the highest accuracy $0.734$, $98.5\%$ execution safety, and $4.68$ search steps.

\begin{table}[t]
\centering
\caption{\textbf{Ablation analysis} on the RichMainBody.}
\label{tab:comprehensive_ablation}
\resizebox{0.68\textwidth}{!}{%
\begin{tabular}{l|ccc}
\toprule
\multicolumn{4}{c}{\textbf{Architectures \& Agent Roles}} \\
\midrule
\textbf{Configuration} & \textbf{F1} & \textbf{Avg. Steps} & \textbf{Compilation (\%)} \\
\midrule
(1) Single-Step Gen & 0.513 & 1.00 & 68.2 \\
(2) w/o $\mathcal{A}_R$ & 0.613 & 6.84 & 84.5 \\
(3) w/o $\mathcal{A}_C$ & 0.564 & 10.00 & 71.0 \\
(4) w/o $S_p$ (Single-Page) & 0.597 & 7.15 & 90.1 \\
(5) Random Clustering & 0.499 & 10.00 & 64.2 \\
\rowcolor[HTML]{EFEFEF} 
\textbf{(6) Full} & \textbf{0.734} & \textbf{4.68} & \textbf{98.5} \\
\midrule
\multicolumn{4}{c}{\textbf{Search Hyperparameters ($|\mathcal{S}|$ \& $h_{\max}$)}} \\
\midrule
\textbf{Hyperparameters} & \textbf{F1} & \textbf{Relative Cost} & \textbf{Compilation (\%)} \\
\midrule
$|\mathcal{S}|=1, h_{\max}=3$ & 0.622 & 0.15$\times$ & 81.4 \\
$|\mathcal{S}|=3, h_{\max}=5$ & 0.684 & 0.42$\times$ & 91.2 \\
$|\mathcal{S}|=5, h_{\max}=5$ & 0.711 & 0.65$\times$ & 94.6 \\
$|\mathcal{S}|=3, h_{\max}=10$ & 0.718 & 0.81$\times$ & 96.0 \\
\rowcolor[HTML]{EFEFEF} 
\textbf{$|\mathcal{S}|=\mathbf{5}, h_{\max}=\mathbf{10}$} & \textbf{0.734} & \textbf{1.00$\times$} & \textbf{98.5} \\
$|\mathcal{S}|=7, h_{\max}=10$ & 0.739 & 1.48$\times$ & 98.5 \\
$|\mathcal{S}|=10, h_{\max}=15$ & 0.743 & 3.20$\times$ & 99.1 \\
\bottomrule
\end{tabular}
}
\end{table}

\begin{table}[t]
\centering
\caption{\textbf{Program complexity of \textsc{NSR} and rule-based baselines.} Top: distribution of \textsc{NSR}-searched programs across 100 clusters. Bottom: mean complexity comparison with hand-written extractors.}
\label{tab:complexity_comparison}
\resizebox{0.78\textwidth}{!}{%
\begin{tabular}{l|ccccc}
\toprule
\textbf{Method / Metric} & \textbf{LOC} & \textbf{Vocabulary $n_V$} & \textbf{Max CC} & \textbf{Halstead $V$} & \textbf{Effort $E$} \\
\midrule
\rowcolor[HTML]{F2F2F2}
\multicolumn{6}{c}{\textbf{Statistical Distribution of \textsc{NSR}-Searched Programs (Ours)}} \\
\textsc{NSR} (Mean)     & 104.6 & 26.4 & 8.2  & 193   & 987   \\
\textsc{NSR} (Min)      & 93.0  & 23.0 & 7.0  & 154   & 740   \\
\textsc{NSR} (Max)      & 237.0 & 101.0 & 24.0 & 1,192 & 8,449 \\
\midrule
\rowcolor[HTML]{F2F2F2}
\multicolumn{6}{c}{\textbf{Complexity Comparison with Rule-based Baselines}} \\
\textbf{\textsc{NSR} (Mean)} & \textbf{104.6} & \textbf{26.4} & \textbf{8.2} & \textbf{193} & \textbf{987} \\
BoilerPy3                    & 1,775 & 389   & 16.0 & 7,683  & 96,563 \\
Readability                  & 810   & 337   & 46.0 & 4,971  & 57,914 \\
Trafilatura                  & 3,199 & 1,009 & 42.0 & 19,079 & 192,906 \\
GNE                          & 776   & 190   & 18.0 & 2,400  & 16,582 \\
\bottomrule
\end{tabular}
}
\end{table}

\paragraph{\textbf{Efficiency-Accuracy Trade-off.}}
To justify our design choices, we evaluate the trade-offs between search efficiency and extraction accuracy by ablating the number of Page Samplers ($|\mathcal{S}|$) and maximum page iterations ($h_{max}$) in Table~\ref{tab:comprehensive_ablation}. Specifically, increasing $|\mathcal{S}|$ expands structural coverage during initialization to prevent biased extraction strategies, while extending $h_{max}$ drives the agent to resolve intricate structural variations across pages. 
Both dimensions yield positive gains: scaling from a minimal configuration ($|\mathcal{S}|=1, h_{max}=3$) to our default setup ($|\mathcal{S}|=5, h_{max}=10$) boosts the F1 score from $0.622$ to $0.734$. However, scaling beyond this default configuration yields severe diminishing returns. For instance, further expanding the parameters to $|\mathcal{S}|=10, h_{max}=15$ only marginally improves the F1 score by $0.009$ while more than tripling the token overhead. This solidifies our default setting ($|\mathcal{S}|=5, h_{max}=10$) as the optimal spot, maximizing extraction accuracy while maintaining a cost-effective offline search budget.

\subsection{Qualitative Analysis}
\begin{figure}[t]
    \centering
    \includegraphics[width=\textwidth]{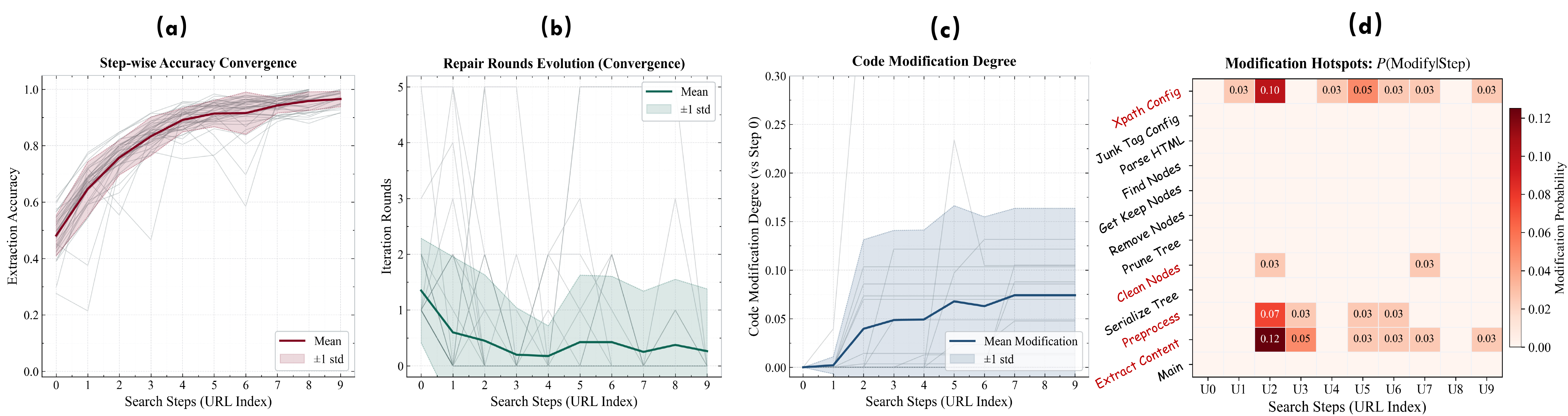}
    \caption{Step-wise optimization dynamics and code evolution of NSR.}
    \label{fig:curve}
\end{figure}

\paragraph{\textbf{Agentic Searching Analysis.}} To analyze the searching dynamics, we track the step-wise extraction accuracy and program repair rounds across $10$ sequential search steps over $40$ representative clusters from RichMainBody.
As shown in Figure~\ref{fig:curve} (left), accuracy exhibits rapid, monotonic convergence. From $U_0$ to $U_2$, accuracy climbs sharply as the Reference Agent ($\mathcal{A}_R$) bootstraps a viable draft and the Actor Agent ($\mathcal{A}_O$) resolves coarse structural mismatches. By $U_4$, the curve plateaus as programs approach optimal performance. This progression is closely mirrored by the search complexity (Figure~\ref{fig:curve}, right). At $U_0$, program repair rounds peak (averaging 2--3 rounds), reflecting intensive structural exploration to adapt the initial code to diverse DOM layouts. 
Notably, as structural consensus is synthesized into the symbolic program, the average repair rounds drop sharply, stabilizing near zero by $U_5$. This decay aligns perfectly with the accuracy plateau, providing strong empirical evidence of self-convergence: the generative gradients $g_t$ successfully steer the symbolic decoders toward a highly robust, crystallized state.

\paragraph{\textbf{Behaviors of Actor $\mathcal{A}_O$.}}
To investigate how the Actor Agent ($\mathcal{A}_O$) optimizes programs under the Critic's guidance, we analyze the spatiotemporal dynamics of code modifications (Figure~\ref{fig:curve}). 
As shown, the most aggressive edits typically peak at $U_1$ (the second step), indicating that $\mathcal{A}_O$ immediately begins exploring program generalization. This modification activity stabilizes after $U_5$, suggesting that $\mathcal{A}_O$ successfully generalizes the program by introducing robust conditional logic and error-handling rather than causing redundant code bloat. 
The modification heatmap further reveals this evolutionary priority: early steps exhibit intensive modifications concentrated on configuration alignment (\texttt{Xpath Config}) and core logic fixes (\texttt{Extract Content}). In contrast, general-purpose modules like HTML parsing and tree pruning remain unmodified. In later steps, modification frequency decays to zero, demonstrating that $\mathcal{A}_O$ successfully crystallizes the program into a stable, minimal symbolic decoder.

\paragraph{\textbf{Formal Interpretability and Code Quality.}}
Unlike black-box neural extractors, \textsc{NSR} compiles reasoning into deterministic, \underline{white-box} symbolic programs. To evaluate their complexity and verifiability, we benchmark \textsc{NSR}-searched decoders against four representative rule-based baselines on RichMainBody (Table~\ref{tab:complexity_comparison}). Our synthesized programs are highly compact and structured, averaging only $104.6$ Lines of Code (LOC), with low control-flow complexity (Max CC $=8.2$) and low Halstead effort ($E=987$). 
Traditional heuristic engines suffer from severe code bloat and high complexity (e.g., \textit{Readability} and \textit{Trafilatura}), while minimalist libraries like \textit{GNE} lack robust exception handling. In contrast, \textsc{NSR} maintains a minimal footprint while preserving expressive control logic. Crucially, \textsc{NSR}'s Halstead Effort represents a $98.3\%$ and $99.5\%$ reduction in cognitive understanding cost compared to \textit{Readability} and \textit{Trafilatura}, respectively. This minimal complexity allows developers to audit the entire decoder rapidly, securing safety and compliance guarantees that neural-only methods cannot provide.

\paragraph{\textbf{LLM Pre-training and Q\&A Data Quality.}}
We further validate whether improved web extraction quality translates into stronger downstream utility. 
We sample 30M webpages and construct corpora using different extraction methods. Each corpus is then used to continually pre-train a Qwen3-0.6B base model, followed by evaluation on MMLU \citep{hendrycks2020measuring}, ARC-C \citep{clark2018think}, MATH \citep{hendrycks2021measuring}, and DROP \citep{dua2019drop}. As shown in Table~\ref{tab:downstream_tasks}, better extraction consistently leads to stronger post-CPT performance.
We also evaluate a Web-QA setting. Specifically, we randomly sample 683 webpages and generate 5 QA pairs per page. For each webpage, the main-body text extracted by a given method is used as the sole reference context for answering. \textsc{NSR} achieves the best QA accuracy of 70.40\%. Notably, the rule-based \textit{Trafilatura} surpasses the neural extractor \textit{Dripper-0.6B}. The reason is that rule-based extractors often favor recall over precision, retaining more potentially answer-relevant content at the cost of additional noise. The results suggest that \textsc{NSR} not only improves extraction fidelity, but also yields more useful web corpora for both pre-training and knowledge-intensive reasoning.

\begin{table}[t]
\centering
\caption{Downstream performance evaluation of models trained on web corpora extracted by different paradigms.}
\label{tab:downstream_tasks}
\resizebox{0.78\textwidth}{!}{%
\begin{tabular}{lccccc}
\toprule[1.5pt]
\multirow{2}{*}{\textbf{Data Engine}} & \multicolumn{4}{c}{\textbf{Continual Pre-training (CPT)}} & \textbf{Q\&A} \\
\cline{2-5} \cline{6-6}
 & \textbf{MMLU} & \textbf{ARC-C} & \textbf{MATH} & \textbf{DROP} & \textbf{Web-QA} \\
\midrule
\textit{w/o CPT} \\
Base Model & 49.91\% & 66.98\% & 25.98\% & 19.77\% & --- \\
\midrule
\textit{Rule-Based} \\
magic-html \citep{magic_html} & 50.84\% & 67.65\% & 26.41\% & 20.03\% & 65.60\% \\
Trafilatura \citep{barbaresi2021trafilatura} & 51.03\% & 67.92\% & 26.73\% & 20.12\% & 67.55\% \\
\midrule
\textit{Neural-Based} \\
Dripper-0.6B \citep{liu2025dripper} & 51.27\% & 68.11\% & 26.88\% & 20.25\% & 66.68\%\\
\midrule
\textit{Ours} \\
\rowcolor[HTML]{EFEFEF}
\textbf{NSR (Ours)} & \textbf{52.14\%} & \textbf{68.54\%} & \textbf{27.65\%} & \textbf{20.44\%} & \textbf{70.40\%} \\
\bottomrule[1.5pt]
\end{tabular}%
}
\end{table}

\begin{figure}[t]
    \centering
    \includegraphics[width=0.72\textwidth]{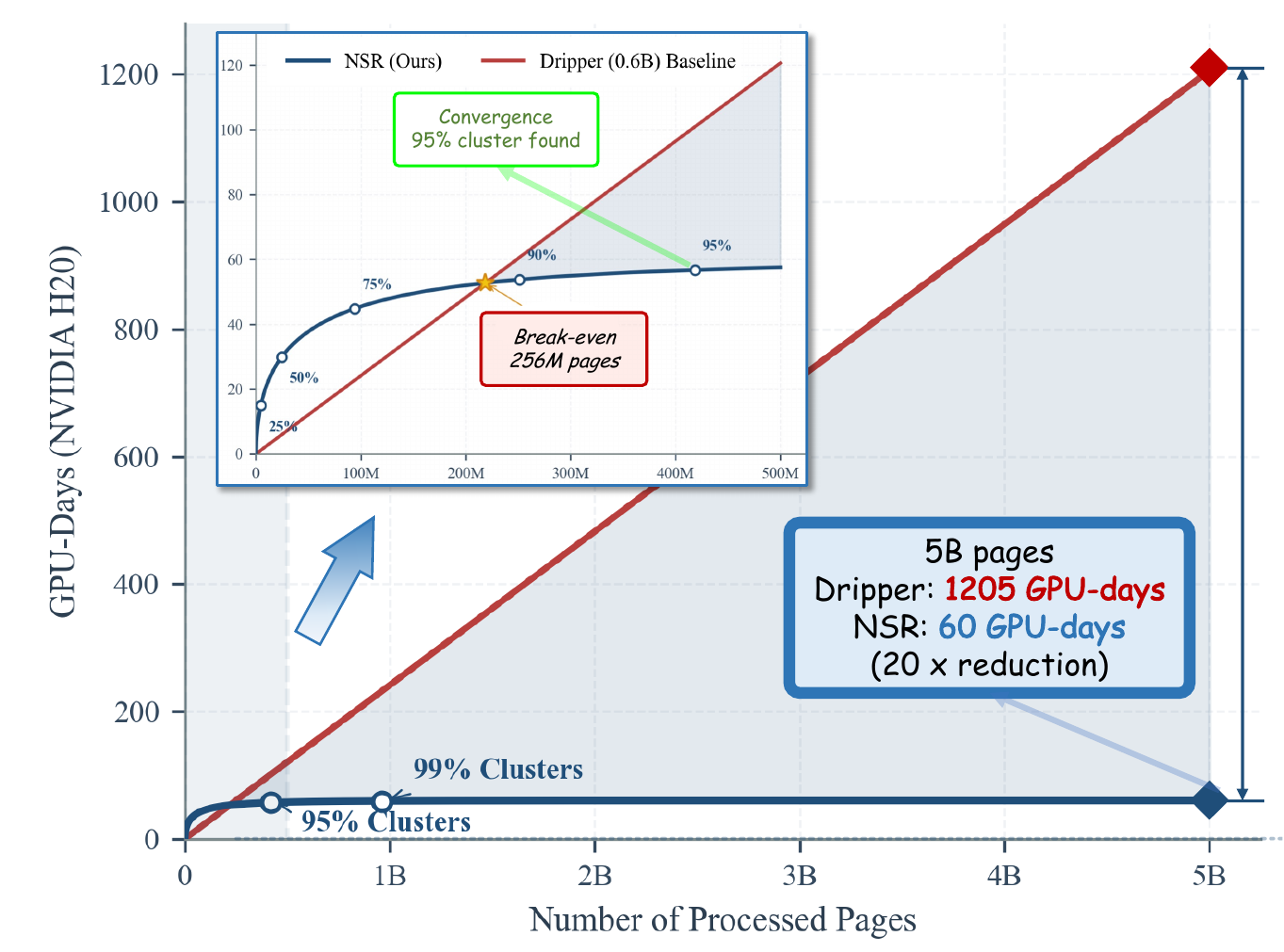}
    \caption{Comparison of resource consumption curves on 5B webpages.}
    \label{fig:scale}
\end{figure}

\paragraph{\textbf{Deployment on 5B Pages Engine.}}
To evaluate production-scale efficiency, we benchmark \textsc{NSR} against the SOTA neural extractor, \textit{Dripper-0.6B}, on a web-scale task comprising \textbf{5B webpages} deployed on a 1,000 NVIDIA H20 GPU cluster. For \textit{Dripper-0.6B}, processing 5B pages consumed \textbf{1,205.6 GPU-days}, requiring $28.9$ hours of wall-clock time even under massive parallelization. Such a massive GPU footprint makes continuous web-scale crawling financially and environmentally prohibitive. In contrast, our clustering algorithm groups the 5B pages into $50{,}000$ representative clusters, allowing \textsc{NSR} to bypass page-by-page neural inference. For each cluster, Agentic Searching consumes an average of $45$ LLM calls, $905\text{K}$ input and 
$19\text{K}$ output tokens, after which the remaining 5B pages are processed directly on CPUs. During searching, the NSR achieves a measured prefill throughput of 
$12{,}300$ tokens/s ($50\%$ MFU) under a $47{:}1$ input-to-output ratio, while the bandwidth-bound decoding phase ($8\%$ of GPU time) runs at 
$3{,}200$ tokens/s. Factoring in a $30\%$ system overhead for I/O, preprocessing, and KV cache, the entire \textsc{NSR} consumes only \textbf{60 GPU-days}---a \underline{20×} compute-budget reduction compared to \textit{Dripper-0.6B}, as shown in Figure~\ref{fig:scale}. Consequently, wall-clock time on the 1,000-GPU cluster is slashed from $28.9$ hours to just 1.4 hours, proving the practical feasibility of continuous web-scale extraction.
Furthermore, since our synthesized program targets DOM structures rather than transient text, subsequent content updates do not invalidate the decoder. While neural extractors must continuously re-run costly forward passes over updated pages, \textsc{NSR} simply re-executes the static Python code on CPUs in microseconds, achieving zero marginal reasoning cost for continuous maintenance.

\section{Conclusions and Future Works}
We introduce \textsc{NSR}, a neural-to-symbolic framework that bridges the gap between deep neural representation and symbolic execution. By distilling the latent structural reasoning of LLMs into deterministic, CPU-executable programs, \textsc{NSR} establishes a cost-effective paradigm for web-scale extraction that completely eliminates online model inference. This methodology decouples the computational complexity of web extraction from the corpus size, transitioning web-scale data engineering from continuous online inference to offline symbolic crystallization.
As a symbolic compression paradigm over layout clusters, \textsc{NSR} inevitably trades absolute structural coverage for extreme execution efficiency. By optimizing for consensus structures, the synthesized decoders may occasionally overlook highly anomalous layout outliers. To mitigate this, exception-handling fallbacks can be embedded proactively into the synthesized code to fallback to robust heuristics upon structural anomalies. Future work will explore active boundary sampling and hybrid architectures that integrate lightweight visual-modal feedback to expand the generalization boundaries of compiled decoders.

\clearpage
\bibliography{reference}

\clearpage
\appendix
\section{Data Processing}
To support efficient code synthesis, LLM agents require HTML inputs that are compact yet structurally faithful. We therefore apply a deterministic cleaning pipeline before encoding. Specifically, we remove non-semantic declarations and comments, prune non-content subtrees and visually irrelevant DOM nodes, discard presentation-only attributes while retaining structural identifiers such as \textit{id} and \textit{class}, truncate text nodes to a fixed budget, and eliminate redundant inter-tag whitespace. This preprocessing substantially reduces token overhead---typically by about an order of magnitude---while preserving the structural cues most critical for agentic searching.

\section{Ablation Studies and Efficiency Analysis}
\subsection{Effect of Search-Unit LLMs} 
We study how the choice of LLM search unit affects the quality of \textsc{NSR}. In all settings, the overall agentic search pipeline, search budget, clustering strategy, and execution environment remain unchanged; only the backbone LLM used as the search unit is varied. We compare \textit{Qwen3-8B} \citep{yang2025qwen3}, \textit{Qwen3-14B} \citep{yang2025qwen3}, \textit{Qwen3.6-27B} \citep{yang2025qwen3}, \textit{DeepSeek-V4} (1.6T) \citep{guo2025deepseek}.
Table~\ref{tab:appendix_search_unit_llms} reports the results on \textit{RichMainBody}. Overall, stronger search-unit LLMs tend to produce better symbolic decoders, confirming that the quality of offline neural search affects the final symbolic extraction performance. At the same time, \textsc{NSR} remains highly competitive even when instantiated with smaller models such as \textit{Qwen3-8B} and \textit{Qwen3-14B}, suggesting that the gains do not solely stem from scaling up the search unit, but also from the robustness of the framework itself. Among the compared models, \textit{Qwen3.6-27B} offers the most favorable balance between search quality and model cost, and is therefore adopted as the default configuration. These results indicate that \textsc{NSR} is robust across a wide range of search-unit LLMs, while still benefiting from stronger models when additional search capability is available.

\begin{table}[t]
\centering
\caption{Effect of different LLM search units on RichMainBody (\textsc{NSR-Cluster}).}
\label{tab:appendix_search_unit_llms}
\begin{tabular}{lcc}
\toprule
\textbf{Agentic Search Unit} & \textbf{F1 Score} & \textbf{Normalized ED} \\
\midrule
Qwen3-8B \citep{yang2025qwen3}   & 0.6735 & 0.7182 \\
Qwen3-14B \citep{yang2025qwen3}  & 0.7088 & 0.7541 \\
\textbf{Qwen3.6-27B} \citep{yang2025qwen3} & \textbf{0.7342} & \textbf{0.7937} \\
DeepSeek-V4 \citep{guo2025deepseek}  & 0.7461 & 0.8012 \\
\bottomrule
\end{tabular}
\end{table}

\subsection{Token Usage Across Search-Agents}
\begin{figure}[t]
    \centering
    \includegraphics[width=0.78\textwidth]{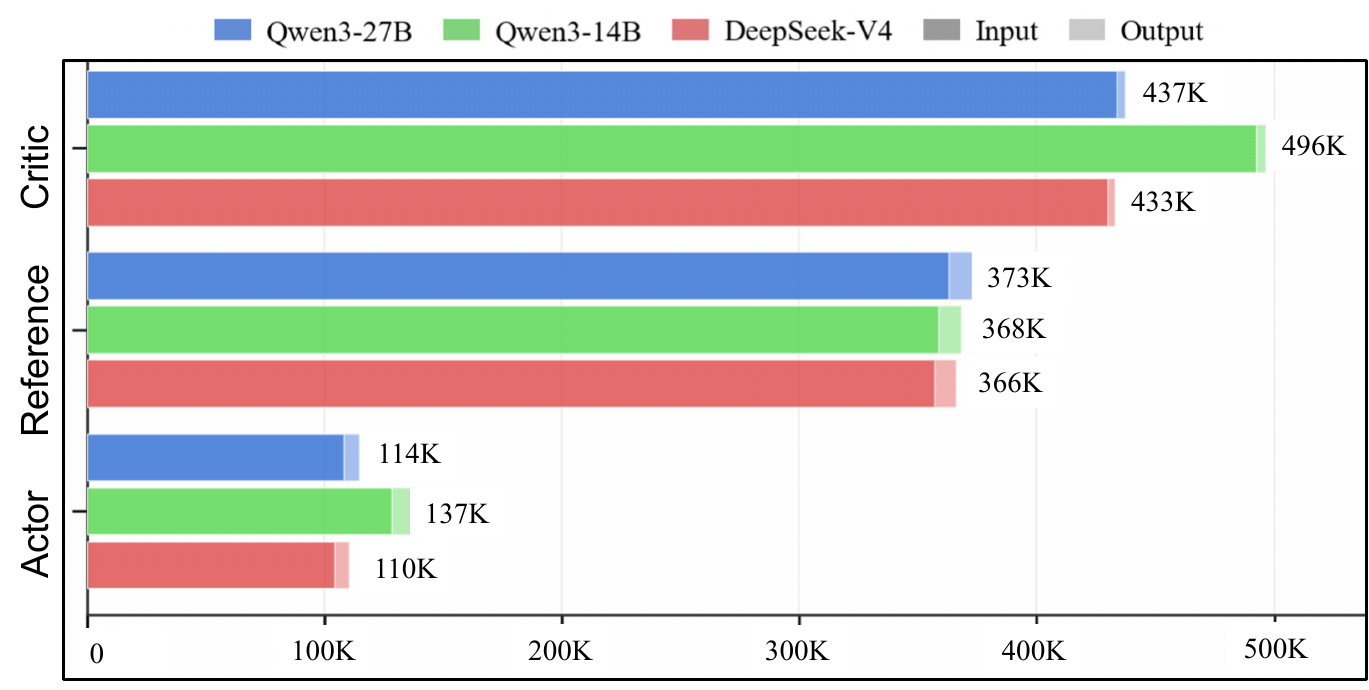}
    \caption{Average per-role token usage under different search-unit LLMs on RichMainBody.}
    \label{fig:token}
\end{figure}

We further analyze the token usage of \textsc{NSR} under different search-unit LLMs. Figure~\ref{fig:token} reports the average input and output tokens consumed by each agent role on \textit{RichMainBody}, comparing \textit{Qwen3-14B}, \textit{Qwen3.6-27B}, and \textit{DeepSeek-V4}.
Overall, stronger search-unit LLMs tend to require fewer tokens during agentic search. \textit{Qwen3-14B} incurs the highest token usage, indicating that weaker models typically need more rounds of planning, revision, and verification before converging to a satisfactory symbolic program. In contrast, \textit{Qwen3.6-27B} and \textit{DeepSeek-V4} are markedly more token-efficient, suggesting that stronger models can reach better search decisions with fewer corrective interactions.
A consistent pattern across all models is that the \textit{Critic} agent dominates the total token budget, followed by \textit{Reference} agent, while \textit{Actor} agent remains comparatively lightweight. This indicates that the major cost of agentic search lies in long-context evaluation and high-level coordination, rather than low-level code editing.

\section{Case Study}
\subsection{Example Symbolic Decoder}
To illustrate the concrete output of \textsc{NSR}, we present a representative symbolic decoder $f^*_j$ synthesized for one structural cluster $C_j$. Rather than relying on online neural inference, the decoder is a deterministic program that operates directly on the DOM tree. It first localizes target nodes using cluster-specific XPath rules $\mathcal{X}_j$, removes nuisance modules $\mathcal{N}_j$ inside the target region, preserves the relevant structural context through whitelist-based pruning, and finally compiles the cleaned subtree into structured Markdown $y$ as output using the synthesized schema $\mathcal{M}_j$.

We retain only the core symbolic logic, and show a simplified decoder execution pipeline in Algorithm~\ref{alg:nsr_decoder}. Although the exact XPath rules and nuisance patterns vary across clusters, the overall program structure remains highly consistent across synthesized decoders. This example illustrates how \textsc{NSR} transforms LLM reasoning into compact, interpretable, and executable symbolic programs.

\begin{algorithm}[t]
\footnotesize
\def\algorithmicrequire{\textbf{Input:}}
\def\algorithmicensure{\textbf{Output:}}
\caption{Deterministic execution of the decoder $f^*_j$}
\label{alg:nsr_decoder}
\begin{algorithmic}[1]
    \REQUIRE Webpage $h$.
    \ENSURE Reconstructed Markdown main text $y$.
    
    \STATE \textbf{\textcolor{blue!80!black}{// 1. Synthesized Declarative Rules for Cluster $C_j$}}
    \STATE $\mathcal{X}_j \leftarrow \{\texttt{"//div[@class='content']"}\}$ \COMMENT{\textcolor{gray}{Target content container}}
    \STATE $\mathcal{N}_j \leftarrow \{\texttt{".//div[@id='ads']"}, \texttt{".//div[@id='comments']"}\}$ \COMMENT{\textcolor{gray}{Local boilerplates}}
    \STATE $\mathcal{M}_j \leftarrow \{\text{rating bars} \to \text{scores}\}$ \COMMENT{\textcolor{gray}{Translation schema}}
    \STATE $\mathcal{T}_{\text{system}} \leftarrow \{\texttt{"script"}, \texttt{"style"}, \texttt{"noscript"}\}$ \COMMENT{\textcolor{gray}{System-level junk tags}}
    
    \STATE \textbf{\textcolor{blue!80!black}{// 2. Imperative Execution Pipeline}}
    \STATE $T \leftarrow \text{ParseToDOM}(h)$
    \STATE $V_{\text{target}} \leftarrow \text{Query}(T, \mathcal{X}_j)$ \COMMENT{\textcolor{gray}{Locate target regions}}
    \IF{$V_{\text{target}} = \emptyset$}
        \RETURN \texttt{REJECT} \COMMENT{\textcolor{gray}{Fallback routing for outliers}}
    \ENDIF
    
    \STATE \textbf{\textcolor{blue!80!black}{// Phase A: Localized Noise Purging}}
    \FOR{each $v \in V_{\text{target}}$}
        \STATE $\text{PruneNodes}(v, \mathcal{N}_j)$ \COMMENT{\textcolor{gray}{Strip target-embedded local widgets}}
    \ENDFOR
    
    \STATE \textbf{\textcolor{blue!80!black}{// Phase B: Global Whitelist Construction}}
    \STATE $S_{\text{keep}} \leftarrow \bigcup_{v \in V_{\text{target}}} \left( \text{Descendants}(v) \cup \text{Ancestors}(v) \right)$
    
    \STATE \textsl{\textbf{\textcolor{blue!80!black}{// Phase C: Bottom-Up Pruning with Tail-Text Conservation}}}
    \FOR{each node $u \in T$ in post-order}
        \IF{$u \notin S_{\text{keep}}$ or $\text{Tag}(u) \in \mathcal{T}_{\text{system}}$}
            \STATE $\text{SafeRemoveNode}(u)$ \COMMENT{\textcolor{gray}{Conserve tail text to avoid loss}}
        \ENDIF
    \ENDFOR
    
    \STATE \textbf{\textcolor{blue!80!black}{// Phase D: Semantic Translation \& Markdown Compilation}}
    \STATE $y \leftarrow \text{CompileToMarkdown}(T, \mathcal{M}_j)$ \COMMENT{\textcolor{gray}{Map DOM to explicit Markdown}}
    \RETURN $y$
\end{algorithmic}
\end{algorithm}

\subsection{Emergent Reconstruction}
\begin{figure}[t]
    \centering
    \includegraphics[width=0.78\textwidth]{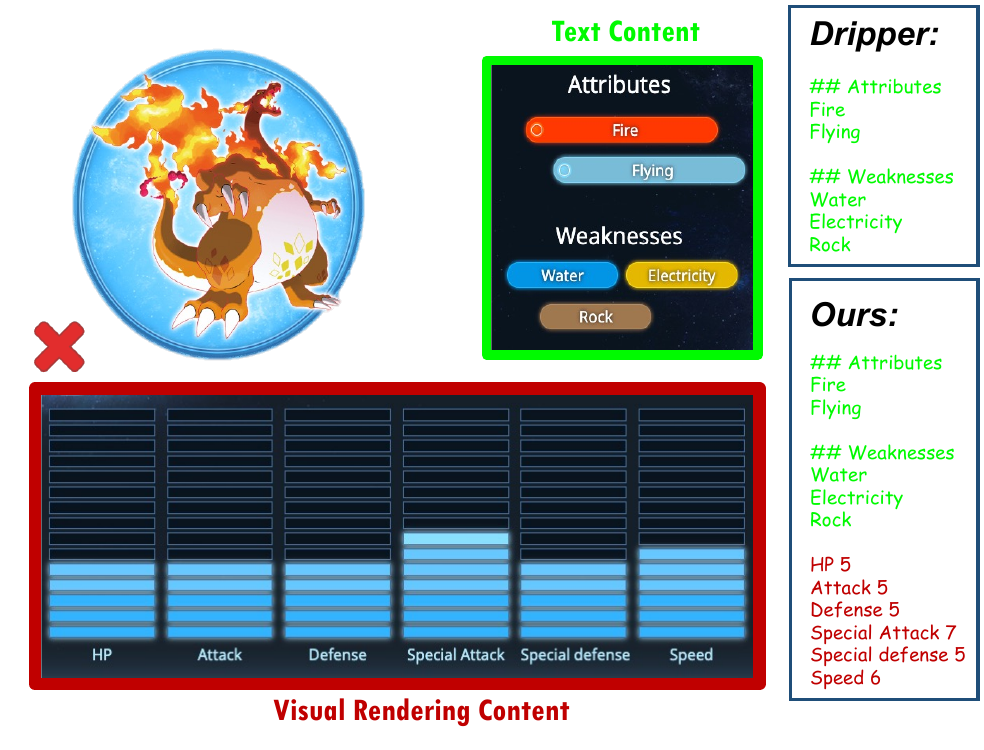}
    \caption{Extraction results of NSR and the sequence labeling method Dripper in complex cases.}
    \label{fig:pokemon}
\end{figure}

We highlight a representative failure mode for conventional node-level extraction methods. As shown in Figure~\ref{fig:pokemon}, key information is not explicitly stored as textual values in the DOM, but is instead encoded through visual or compositional structure: the ``ability'' section is rendered as a set of filled status bars, while the underlying DOM contains only repeated scale elements rather than explicit numeric scores.

For methods based on node labeling, selector matching, or direct DOM-node supervision \citep{liu2025dripper, magic_html}, this setting is fundamentally challenging. Since no target number is explicitly present in a single node, the extraction target cannot be recovered by simply selecting the correct subtree or tagging the correct span. Instead, successful extraction requires reconstructing the intended semantic representation from the page structure itself.
\textsc{NSR} exhibits this behavior. In such cases, the synthesized symbolic decoder does not merely copy visible nodes, it infers the latent content schema encoded by the page layout and reconstructs the output accordingly. This represents a qualitatively \textbf{emergent reconstruction} capability: the system moves beyond node-level extraction and learns to compile structural regularities into executable symbolic logic. As a result, \textsc{NSR} can handle webpages whose informative content is only implicitly expressed in the DOM, substantially extending the scope of extraction beyond existing node-annotation-based approaches.

\subsection{Details of RichMainBody Dataset}
\begin{figure}[t]
    \centering
    \includegraphics[width=0.72\textwidth]{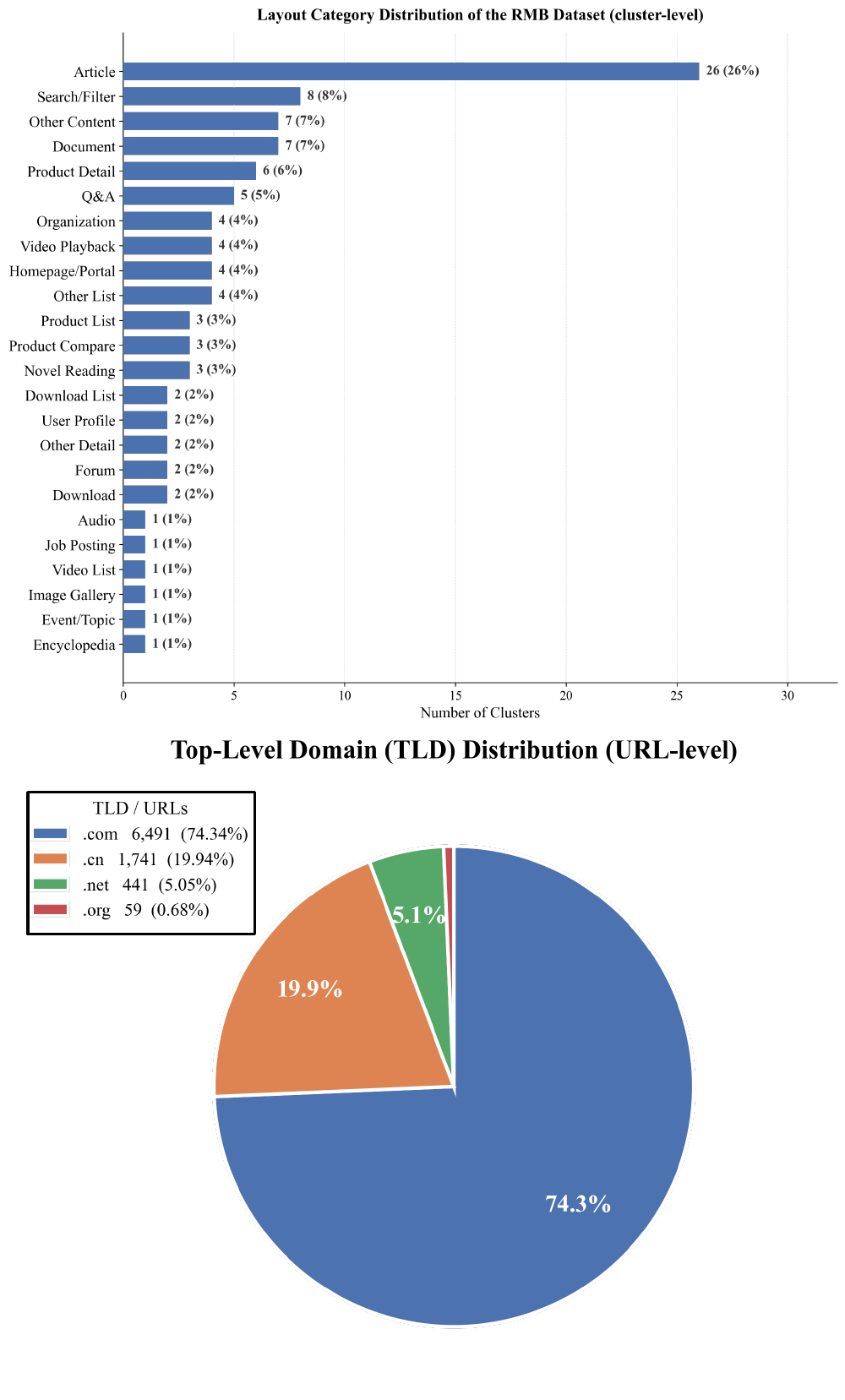}
    \caption{Composition analysis of the RichMainBody (RMB) corpus.}
    \label{fig:richmainbody}
\end{figure}

To characterize the structural diversity and domain coverage of the RichMainBody (RMB) corpus, we analyze its distribution. 
As shown in Figure~\ref{fig:richmainbody}, the 100 structural clusters span 24 distinct layout categories. 
While \textit{Article} pages constitute the largest category (26\%), followed by \textit{Search/Filter} (8\%), \textit{Other Content} (7\%), \textit{Document} (7\%), \textit{Product Detail} (6\%), and \textit{Q\&A} (5\%), the remaining 18 categories collectively cover 41\% of the dataset. 
This structural diversity closely mirrors the open web, ensuring that the corpus avoids template collapse and effectively stress-tests extraction systems across heterogeneous page types (e-commerce, forums, novels, etc.).

\section{Details of Structural Clustering}
We provide additional implementation details of the structural clustering for reproduction.
\subsection{Implementation}
Beyond the high-level description in the main text, we summarize the concrete structural signature, the production pairwise similarity model, and the full clustering pipeline used in deployment.

Table~\ref{tab:clustering_features} summarizes the structural signature and the feature composition of the production matcher. In practice, each page profile is computed once and cached as a compact digest, so that pairwise comparisons can reuse the precomputed DOM statistics without repeated parsing.

\begin{table}[t]
\centering
\caption{Structural signature construction and feature groups used by the production pairwise similarity model.}
\label{tab:clustering_features}
\resizebox{0.85\textwidth}{!}{%
\begin{tabular}{p{3.2cm}p{1.2cm}p{8.5cm}}
\toprule
\textbf{Component} & \textbf{Dim.} & \textbf{Description} \\
\midrule
DOM traversal & -- & Breadth-first traversal of the normalized DOM tree up to depth 12. \\
Node token & -- & For each visited node, record a \texttt{tag.id\#class} token. \\
Node statistics & -- & Record accumulated text length and descendant link/image counts. \\
\midrule
Base structural similarities & 5 & Global structure similarity, CSS-selector overlap, child-list overlap, tag-path overlap, and plain-text similarity. \\
Child-sequence differences & 10 & Level-wise differences computed from \texttt{tag-id-class} child sequences. \\
URL-path features & 3 & Jaccard and token-level overlap features over URL paths. \\
Navigation features & 4 & Jaccard and cosine similarities over breadcrumb and \texttt{<nav>} token sets. \\
\midrule
Similarity model $\mathcal{G}$ & 22 & LightGBM classifier (\texttt{lgbm\_22d\_full}) producing a similarity probability $p$. \\
Decision threshold $\tau$ & -- & Pair is considered structurally similar when $p \geq 0.7$. \\
\bottomrule
\end{tabular}
}
\end{table}

\subsection{Structural Clustering on 5B Pages Engine}
We provide additional details on the structural clustering component that underlies the 5B-page deployment. This stage converts web-scale page collections into a much smaller set of structural representatives, so that symbolic decoders are searched once per cluster and then reused for the remaining pages through lightweight CPU execution.
In our deployment, host-level structural clustering runs on Intel Xeon Platinum 8575C CPUs. Clustering one host requires 30 seconds on a single CPU core. Across the 14{,}664 hosts processed in the 5B-page pipeline, the total clustering cost is 439{,}920 core-seconds, i.e., 122.2 core-hours. Under 100-way CPU parallelism, this stage completes in 4{,}399 seconds (1.22 hours). These measurements show that prototype-based clustering introduces only a small preprocessing cost before decoder search and large-scale execution.

After cluster representatives are established, the remaining pages are processed through cluster matching and symbolic execution rather than page-by-page neural inference. In the 5B-page deployment, matching 5 billion URLs to cluster representatives requires 25\,ms per page on a single CPU core. The post-search execution stage therefore remains fully CPU-executable and highly parallelizable, without requiring persistent GPU inference. The key practical advantage is that \textsc{NSR} performs neural reasoning only at the cluster level, while the subsequent web-scale execution phase consists of CPU-based routing and symbolic decoding. Once representative clusters are identified and decoders are synthesized, the system supports large-scale extraction and repeated recrawling without reintroducing page-level neural inference.
\begin{figure}[t]
    \centering
    \includegraphics[width=0.98\textwidth]{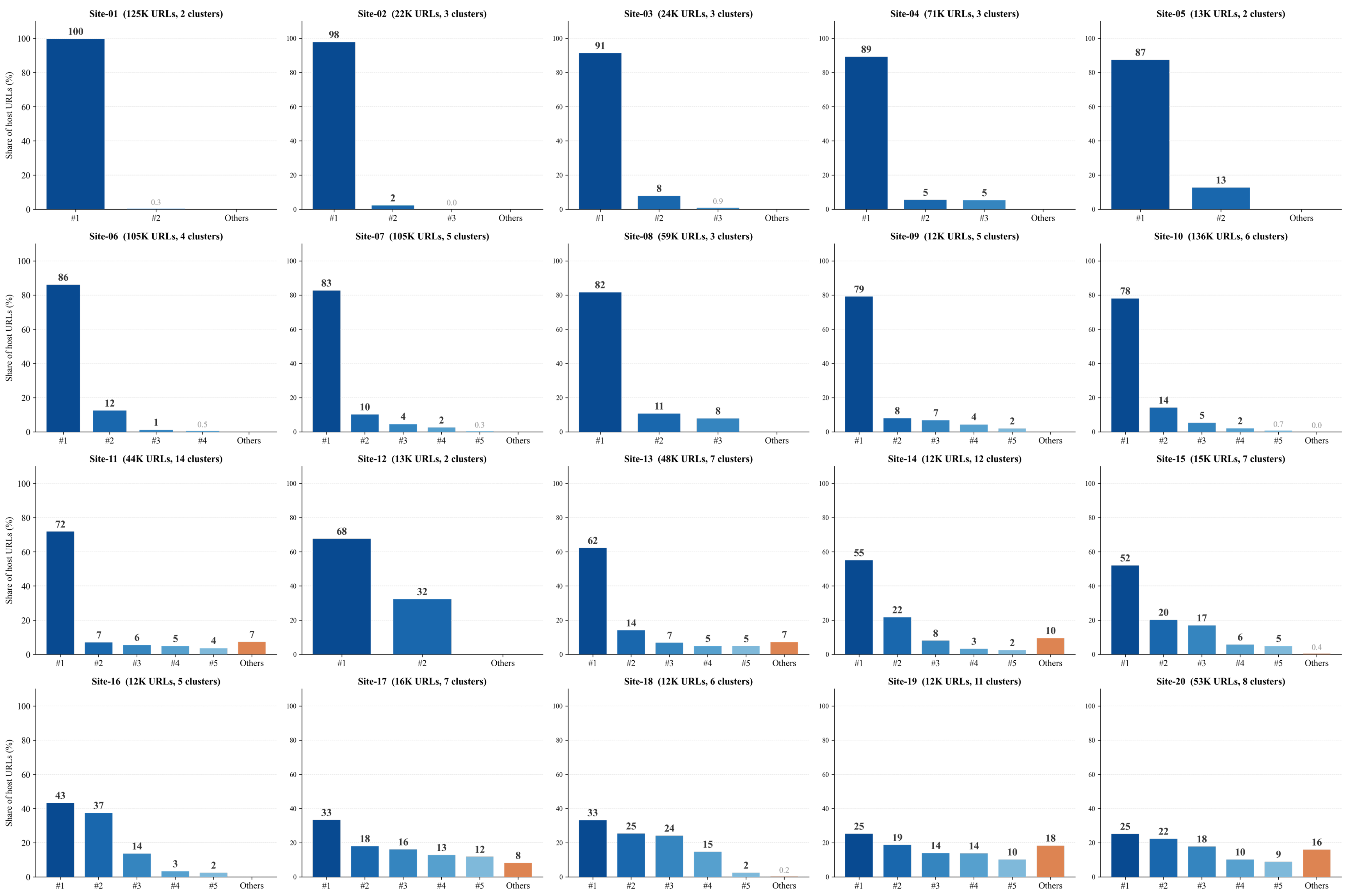}
    \caption{Host-level template concentration and heterogeneity.}
    \label{fig:cluster}
\end{figure}

\subsection{Web-scale Clustering Analysis}
\paragraph{\textbf{Host-Level Heterogeneity.}}
We further analyze the distribution of structural clusters within specific domains. Figure~\ref{fig:cluster} illustrates the URL share of the top-5 structural clusters across 20 representative hosts. Crucially, the empirical results confirm our hypothesis: most hosts are dominated by a handful of recurring templates, where the primary cluster often covers a dominant portion of the host's traffic, and the top-5 clusters collectively span almost the entire site. This high intra-host structural homogeneity presents an ideal scenario for \textsc{NSR}, enabling a minimal set of synthesized decoders to achieve near-complete extraction coverage for an entire domain.

Nevertheless, this concentration is not uniform, revealing a spectrum of host-level structural diversity. As the share of the dominant cluster declines, the proportion of the \textit{Others} category expands, indicating a transition toward more structurally heterogeneous hosts. On these sites, page layouts are distributed across a larger number of distinct, lower-frequency templates. While these domains still benefit from decoder reuse, the reuse pattern is more diffuse, requiring \textsc{NSR} to maintain a larger and more dynamic library of active decoders. This host-level variation underscores that the real-world deployment of \textsc{NSR} must be highly adaptive, simultaneously capitalizing on extreme structural concentration where it exists, and robustly scaling to accommodate richer structural entropy when required.

\begin{figure}[t]
    \centering
    \includegraphics[width=0.78\textwidth]{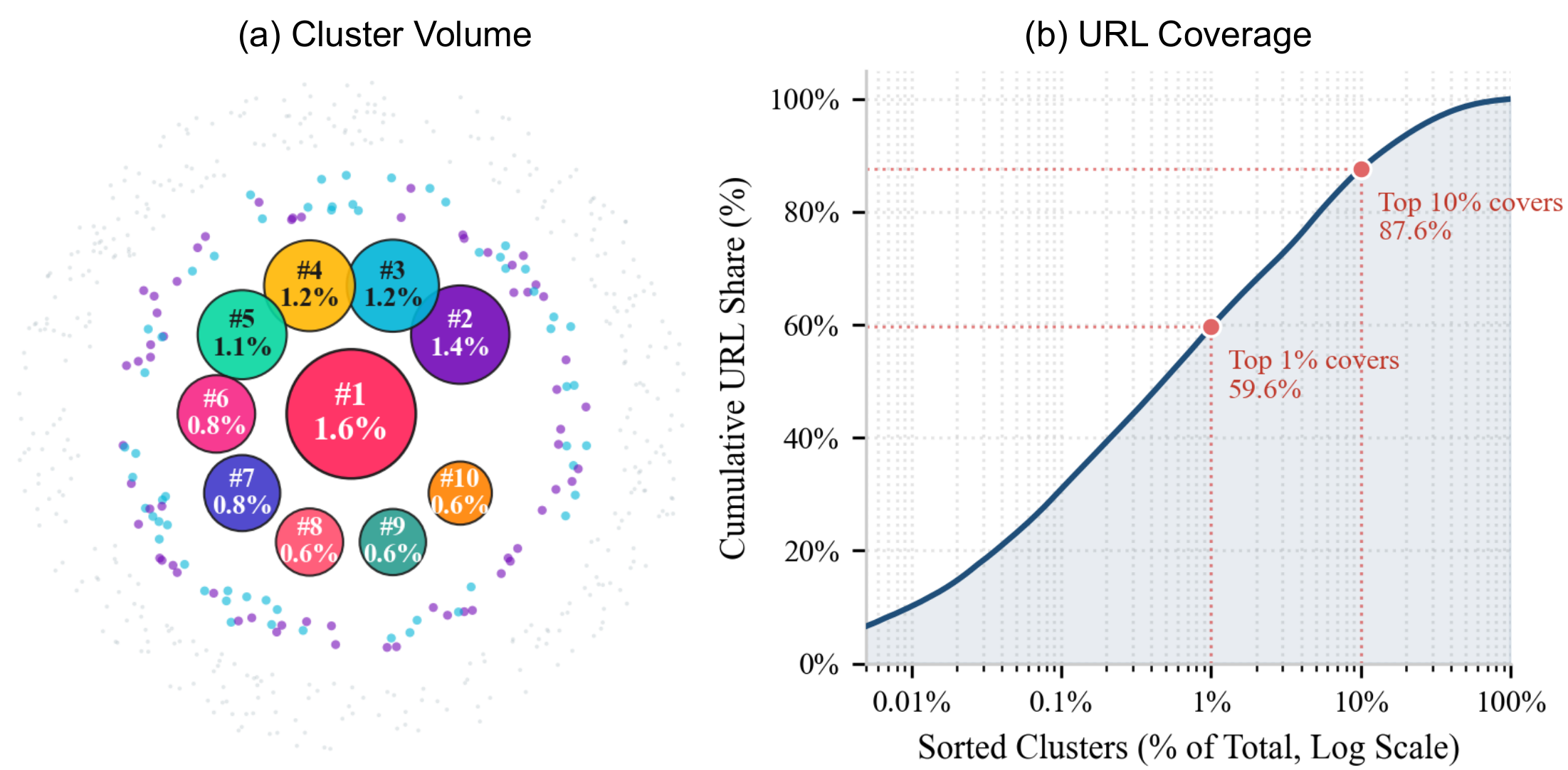}
    \caption{Concentration of structural clusters in the 5B web corpus.}
    \label{fig:longtail}
\end{figure}

\paragraph{\textbf{Long Tail Analysis.}} To characterize the operating regime of \textsc{NSR} on the open web, we analyze how pages are distributed across structural clusters. 
Figure~\ref{fig:longtail} shows a highly concentrated but long-tailed distribution: the top 10 clusters account for 9.9\% of all URLs, the top 1\% cover 59.6\%, and the top 10\% cover 87.6\%. 
The cumulative curve in Figure~\ref{fig:longtail}(b) rises sharply within the first few percent of clusters, indicating that a small number of structural patterns covers most pages. 
This head is favorable for \textsc{NSR}, since decoders are synthesized at the level of structure and can therefore be amortized across many pages.

At the same time, the long tail is crucial: it consists of low-frequency structural patterns that are both harder to collect at scale and typically more challenging to extract from. 
These cases are underrepresented in manually curated rule sets and are also unlikely to be adequately covered by supervised training data, making both rule-based systems and neural extractors brittle outside their frequent patterns. 
By contrast, \textsc{NSR} does not depend on template-specific training coverage. 
Its training-free design allows a large language model to perform zero-shot structural understanding and synthesize symbolic decoders even for previously unseen layouts. 
Overall, the observed distribution highlights the two complementary conditions that define practical web extraction: a concentrated head that enables strong reuse, and a hard long tail that requires generalization beyond collected templates.

\section{System Prompts and Agentic Workflows}
To ensure reproducibility, we detail the formal specifications and system prompts utilized across the \textsc{NSR} framework. Additionally, to define the extraction target for annotation and evaluation, we adopt three principles for determining whether a webpage element belongs to the main content. The same principles are provided to all agents as shared guidance during search, so that initialization, searching, and critic remain aligned with a consistent notion of main-content extraction.

\begin{figure}[htbp]
\centering
\small
\hrule
\vspace{0.5em}
\centering{\textbf{\textsc{NSR} Webpage Main-Content Inclusion Criteria}}
\vspace{0.5em}
\hrule
\vspace{0.8em}
\begin{enumerate}
    \item \textbf{Exclusivity (Topic-Specificity):} Retain only content that is uniquely bound to the current URL and varies with the page topic. Explicitly exclude global scaffolding (e.g., global navigation bars, footers, pagination controls, sidebar widgets), advertisement slots, random recommendation feeds, and session-dependent, real-time dynamic modules. 
    \item \textbf{Core Informational Intent:} Prioritize the primary cognitive core of the document, including titles, publication metadata, main-body text, and essential data/figures. General domain-level declarations are excluded, whereas page-specific critical notifications must be preserved. Disregard comments, social sharing buttons, and cross-promotional recommendation grids.
    \item \textbf{Logical Completeness:} Preserve all auxiliary elements indispensable for decoding the core narrative. This includes inline figures, captions, tables, key terminology callouts, and transitional sentences. Eliminate peripheral navigation aids, archive list panels, and whitespace placeholders.
\end{enumerate}
\vspace{0.5em}
\hrule
\caption{Taxonomy and boundaries of webpage main-content extractions.}
\label{fig:inclusion_criteria}
\end{figure}

\begin{figure}[htbp]
\centering
\small
\hrule
\vspace{0.5em}
\textbf{System Prompt: Page Sampler}
\vspace{0.5em}
\hrule
\vspace{0.8em}
\textbf{Role:} You are an expert Web Layout and Structural Analyst specializing in semantic DOM segmentation and main-content extraction. \\
\textbf{Task:} Given the raw HTML source of a webpage, accurately partition the DOM structure into "Main Content" and "Noise/Peripheral" regions based on the \textit{Inclusion Criteria}. \\
\textbf{Injunctions:}
\begin{itemize}
    \item Read the HTML source hierarchically and match DOM nodes against the \textit{Inclusion Criteria}.
    \item Pinpoint specific structural selectors (e.g., classes, IDs, container tags) that encapsulate the informational core versus those representing global scaffolding.
\end{itemize}
\textbf{Output Format:} Output the partition report directly without showing reasoning chains. Structure your response as:
\begin{itemize}
    \item \textbf{[Main-Content Regions]}: List elements (with tags and identifying attributes) containing the primary narrative.
    \item \textbf{[Peripheral Regions]}: List layout elements (e.g., headers, footers, ads) to be pruned.
\end{itemize}
\vspace{0.5em}
\hrule
\caption{System Prompt for the Layout Profiling phase of the Reference Agent.}
\label{fig:prompt_sampler}
\end{figure}

\begin{figure}[htbp]
\centering
\small
\hrule
\vspace{0.5em}
\textbf{System Prompt: Reference}
\vspace{0.5em}
\hrule
\vspace{0.8em}
\textbf{Role:} You are a Principal Content Mediation Expert responsible for reconciling layout analyses from multiple sampling models to produce a unified, highly generalizable template extraction plan. \\
\textbf{Task:} Analyze several independent layout profiles generated for different URLs within the same structural cluster. Your goal is to output a single, executable, and structurally unambiguous extraction plan. \\
\textbf{Core Directives:}
\begin{itemize}
    \item \textbf{Rule-Based Resolution:} Do not perform naive majority voting. Resolve layout conflicts by strictly checking against the \textit{Inclusion Criteria}.
    \item \textbf{Strict Border Demarcation:} Reject overly broad container definitions. Isolate the exact, minimal DOM subtrees that house the main content while guaranteeing no noise elements leak in.
    \item \textbf{Structural Completeness:} Ensure that primary content holders (e.g., text blocks, media assets) are never left empty unless the page represents a genuine soft-404 or empty state.
\end{itemize}
\textbf{Output Format:}
Generate a structured JSON outlining the unified template extraction plan. Define:
1. The unique layout fingerprint (identifying classes, key parent DOM paths).
2. The specific list of target paths for main-content extraction.
3. The specific list of exclusion paths for boilerplate removal.
\vspace{0.5em}
\hrule
\caption{System Prompt for the Reference Agent.}
\label{fig:prompt_judge}
\end{figure}

\begin{figure}[htbp]
\centering
\small
\hrule
\vspace{0.5em}
\textbf{System Prompt: Actor}
\vspace{0.5em}
\hrule
\vspace{0.8em}
\textbf{Role:} You are a Web Engineer specializing in robust DOM parsing, XPath optimization, and clean Python code synthesis. \\
\textbf{Task:} Given a raw HTML snippet and a target extraction plan, write a modular, highly robust Python program to prune the DOM tree, retaining exclusively the main-content elements. \\
\textbf{Code Constraints:}
\begin{itemize}
    \item The script must strictly implement the following functional signature:
\begin{verbatim}
def extract_content(html: str) -> str:
    """Process the DOM tree and extract main content."""
def main(html_proc: str) -> str:
    """Entry"""
\end{verbatim}
    \item \textbf{Attribute Preservation:} Do not clear or alter existing DOM attributes (e.g., classes, IDs, custom data tags) during processing.
    \item \textbf{Structure-Preserving Pruning:} Retain the original hierarchical structure and textual semantic nodes within the target container. Do not flatten the extracted content into a single text block.
    \item \textbf{XPath Stability:} Formulate stable XPath selectors based on semantic class names, IDs, and tag hierarchies. Avoid relying on highly volatile indices or transient tracking attributes.
\end{itemize}
\textbf{Output Format:} Output only the executable block of Python code, wrapped inside a single Markdown code fence. No explanations are allowed.
\vspace{0.5em}
\hrule
\caption{System Prompt for the Symbolic Code Synthesis phase of the Actor Agent.}
\label{fig:prompt_actor_synthesis}
\end{figure}

\begin{figure}[htbp]
\centering
\small
\hrule
\vspace{0.5em}
\textbf{System Prompt: Actor}
\vspace{0.5em}
\hrule
\vspace{0.8em}
\textbf{Role:} You are a Principal Software Maintenance and Patch Engineer specializing in regression-free code refinement. \\
\textbf{Task:} Refine an existing extraction script based on a failing execution feedback report (critic review) while maintaining backward compatibility with historically correct executions. \\
\textbf{Refinement \& Patching Principles:}
\begin{itemize}
    \item \textbf{Minimal Perturbation (Local Patching):} Modify only the specific lines of code or XPath definitions directly implicated in the failure. Preserve helper functions and general routing logics.
    \item \textbf{Generalization-First (Union Expansion):} When expanding XPaths to capture missing nodes, utilize union operators (e.g., \texttt{|}) or relaxed attribute-matching criteria (e.g., \texttt{contains()}) rather than completely rewriting the selector. This guarantees that previously correct extractions do not regress.
    \item \textbf{Stylistic Multi-Branching:} If the failure indicates a newly encountered layout style within the cluster, implement a defensive branch check based on structural presence rather than overwriting existing heuristics.
\end{itemize}
\textbf{Inputs provided:}
1. Target HTML, 2. Current synthesis code, 3. Critic verdict and detailed failure analysis.
\vspace{0.5em}
\hrule
\caption{System Prompt for the Optimization phase of the Actor Agent.}
\label{fig:prompt_actor_patch}
\end{figure}

\begin{figure}[htbp]
\centering
\small
\hrule
\vspace{0.5em}
\textbf{System Prompt: Critic}
\vspace{0.5em}
\hrule
\vspace{0.8em}
\textbf{Role:} You are a Semantic Audit Expert specializing in textual alignment, content verification, and information completeness analysis. \\
\textbf{Task:} Compare the extracted text against the reference extraction plan and the original webpage content. Determine whether the extraction is aligned, complete, and free of noise. \\
\textbf{Evaluation Guidelines:}
\begin{itemize}
    \item \textbf{Focus on Lexical Semantics:} Ignore formatting discrepancies, white spaces, tag structures, and technical noise (e.g., CSS or JS code chunks). Evaluate based on actual narrative coverage.
    \item \textbf{Exclusion Enforcement:} Verify that no boilerplate text (headers, author lists, or unrelated recommendation links) is present in the extracted output.
    \item \textbf{Precision and Recall Trade-off:} Mark the trial as \texttt{good} if the primary textual information is fully preserved without noise leakage. If there is a missing block of core content or a leakage of boilerplate, label the result as \texttt{bad}.
\end{itemize}
\textbf{Output JSON Schema:}
Your output must be a single, valid JSON object following this schema:
\begin{verbatim}
{
  "judging_result": "good" | "bad",
  "reason": "
    ## Correctly Extracted Content
    1. [Briefly summarize aligned points]
    ## Missing Information
    1. [Specify omissions if bad]
    ## Redundant Information
    1. [Specify noise leaks if bad]
  "
}
\end{verbatim}
\vspace{0.5em}
\hrule
\caption{System Prompt for the Critic Agent.}
\label{fig:prompt_critic}
\end{figure}

\end{document}